RESEARCH ARTICLE · 3D VISION FOR FOREST SCIENCE

# Topology-Aware Skein Transformers for Branching Connectivity Inference and Occluded Tree Reconstruction from 3D Point Clouds

**Rytis Maskeliūnas[1], Arianit Kurti[2], Robertas Damaševičius[1]**

[1] Centre of Real-Time Computer Systems, Kaunas University of Technology, Kaunas, Lithuania
[2] Department of Computer Science and Media Technology, Linnaeus University, Växjö, Sweden

Corresponding author: Rytis Maskeliūnas · rytis.maskeliunas@ktu.lt

**ABSTRACT**

Recovering woody architecture from incomplete three-dimensional point clouds requires resolving ambiguous branch connectivity rather than merely reconstructing missing geometry. This paper introduces **SkTopoFormer**, a topology-aware skein transformer that represents competing local branching configurations as weighted boundary-labelled diagrams and composes them into globally admissible rooted arborescences through connectivity-aware contraction. The framework integrates boundary-conditioned attention, skein recoupling regularization, topology-conditioned continuous geometric decoding, and visibility-aware recurrent verification. An evaluation framework encompassing BioDiv-3DTrees, BRANCH3D, and Barro Colorado Island (BCI) addresses controlled structural occlusion, natural foliage occlusion, cross-sensor reconstruction, and cross-ecosystem generalization. **SkTopoFormer** achieves an occluded branch connectivity F1 (OBC-F1) of 57.48% at 30% hidden centerline length, exceeding the matched graph transformer by 2.32 percentage points, with a candidate recall of 86.73% and a structurally admissible output rate of 98.37%. The contrast between anchored bridge completion (79.8% OBC-F1) and unanchored subtree reconstruction (35.9%) highlights the fundamental importance of topological identifiability. Domain adaptation on BRANCH3D increases OBC-F1 from 48.71% to 63.47%, while the external BCI scenario yields 50.86% OBC-F1 and 73.91% parent-assignment accuracy. These results provide a foundation for uncertainty-aware forest digital twins and computational tree phenotyping.

**KEYWORDS**

- Tree skeletonization
- Point cloud completion
- Skein theory
- Geometric deep learning
- Forest digital twins

## 1 Introduction

Three-dimensional descriptions of woody architecture support forest inventory, biomass estimation, biomechanical assessment, habitat characterization and digital twins. Terrestrial laser scanning (TLS) can capture individual trees at high spatial resolution, yet the acquired points are restricted to surfaces intersected by sensor beams. Foliage, overlapping branches, neighboring trees, range-dependent sampling and limited acquisition viewpoints produce missing observations that are highly structured rather than independently distributed.

Recovering the branching organization of a tree is consequently a different task from interpolating a sparse point cloud. In particular, a geometrically plausible connection between fragments may be biologically incorrect if it assigns a distal branch to the wrong parent axis. Quantitative structure models (QSMs) approximate woody components using geometric primitives [1], [2]. Neural approaches predict local skeleton directions, semantic components or complete point sets [3]–[6]. These representations are valuable, but a deterministic selection of skeleton edges can discard ambiguity before global evidence becomes available. A high pointwise similarity between two reconstructions does not imply that their root-to-tip paths, branching orders or junction assignments coincide. The problem is particularly acute when a junction is entirely absent from the scan, leaving several distal fragments that admit multiple competing explanations.

We approach this problem through a diagrammatic perspective inspired by the skein calculus of Morrison, Peters and Snyder [7]. In that setting, local graphs with fixed boundaries are related through linear combinations, and larger diagrams are evaluated by composition. Biological branching diagrams are not the unoriented planar graphs of a pivotal trivalent category: roots, directed parentage, metric geometry and sensor-conditioned evidence are essential. We develop a different, finite, directed skein calculus whose relations encode expansion of ambiguous observations and exact subdivision equivalence, rather than importing quantum-group identities.

The proposed **SkTopoFormer** comprises a fragment encoder, a boundary-labelled hypothesis generator, a topology-aware transformer, an explicit connectivity contraction layer and a topology-conditioned tubular decoder. In contrast to a point-set decoder, the latter generates continuous centerlines and radius functions conditional on admissible graph states. The model additionally uses a common canonical graph representation to compare predictions under alternative decompositions of the same observation. Figure 1 summarizes the central distinction between the input evidence, its competing structural interpretations and the output posterior.

The contributions are fourfold:

1. We formulate tree reconstruction through a finite attributed skein module with directed boundary interfaces and explicit null, bridge, fork and whorl hypotheses.
2. We introduce boundary-conditioned attention and connectivity-aware weighted contraction, preserving alternative graph states instead of averaging their adjacency structures.
3. We couple topological inference to a boundary-constrained continuous geometric decoder with ray-aware verification and uncertainty decomposition.
4. We define a reference-aware evaluation protocol using BioDiv-3DTrees [8], BRANCH3D [6] and tropical TLS/QSM data [9], including branch-parent-sensitive metrics, controlled occlusion and decomposition consistency.

The scope is aboveground woody architecture without natural grafting; biologically fused branches require a distinct admissibility model.

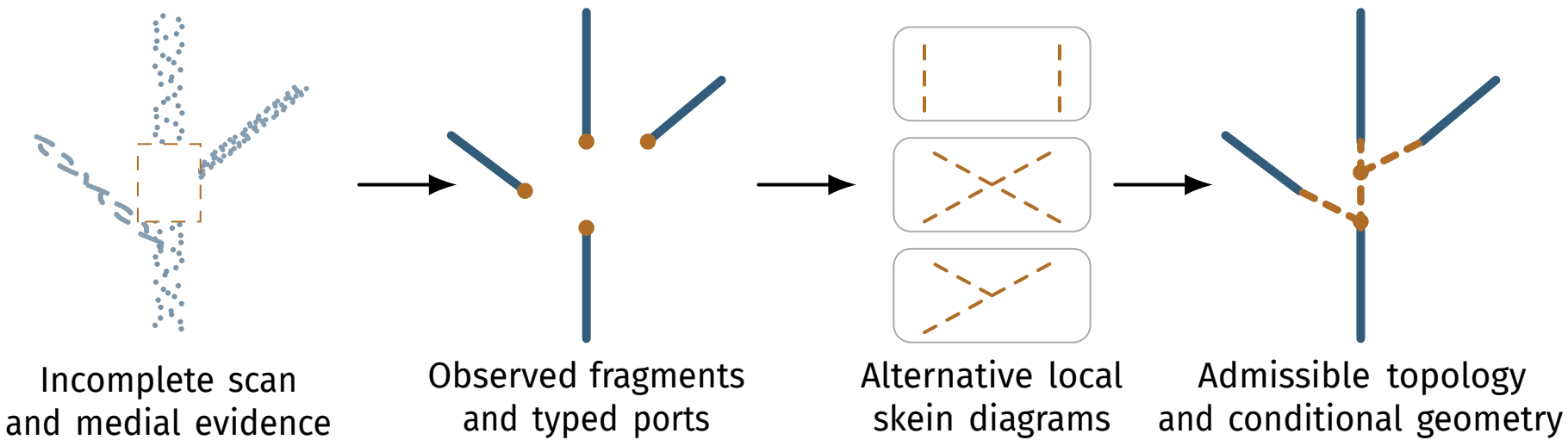

**Figure 1.** Concept of **SkTopoFormer**. Observed fragments (blue) define oriented ports; alternative local diagrams (orange) are composed into an admissible graph before continuous geometry is reconstructed. The dashed paths indicate missing or inferred structure.

## 2 Related work

QSMs estimate woody geometry by fitting connected cylindrical primitives to TLS samples [1]. Treegraph provides architecture-oriented descriptions from TLS data [10], whereas stem-oriented modeling emphasizes trunk cross sections and the geometry of multiple stems [2]. BranchPoseNet uses pose keypoints inferred from projected point-cloud sections to characterize whorl positions and projected branch geometry [11]. Yang et al. use a fixed-size vector of resampled trunk and lateral branch coordinates to infer two-dimensional architecture from a single RGB image [12]. These approaches motivate our combination of continuous curves, variable-size structural graphs and branching event recognition. A QSM is itself an estimated model, not a direct measurement of invisible branches; a benchmark based on QSMs must distinguish model agreement from physical truth.

TreePartNet learns branch and joint decomposition [3]; Smart-Tree predicts medial-axis information and builds a skeleton [4]. DiffTS combines denoising diffusion for node positions and directions with minimum spanning tree construction, and introduces the repeated orchard scan benchmark BRANCH3D [6]. A spanning tree prevents cycles but does not by itself preserve biologically correct attachment, and selecting edges independently is restrictive when a latent junction jointly determines several connections. Generic point architectures such as PointNet++ [13] and Point Transformer [14] provide local geometric features. PoinTr [15] and its tree-specific adaptation [5] learn completion of missing points. Skeleton-embedded completion [16] emphasizes branch structure. **SkTopoFormer** differs by retaining mutually exclusive topology hypotheses, using explicit boundary composition and decoding geometry conditional on a discrete graph.

The Kauffman bracket illustrates how local replacements can evaluate complicated diagrams [17]. Trivalent diagram spaces and relations derived through pairings are developed in [7]; spiders provide examples of diagrammatic representation theory [18]. Our construction uses a free module and boundary-preserving gluing but does not assume planar isotopy preserves metric attributes or that biological forks are rotationally invariant. Weighted sums over discrete hypotheses are familiar in graphical models [19], [20]; tensor contraction and variable elimination are established computational devices. The contribution is their realization on directed connectivity-labelled diagram states coupled to learned geometric evidence, not a new generic sum-product algorithm. Structural comparisons are related to graph edit distance [21], curve similarity [22], and topology-aware segmentation [23].

**Table 1.** Conceptual comparison of reconstruction paradigms. Entries refer to the cited formulations, not to a benchmark ranking.

| Method | Primary output | Connectivity mechanism | Competing graph states | Continuous hidden geometry |
| --- | --- | --- | --- | --- |
| TreeQSM [1] | Cylinder model | Geometric neighborhood | No | Cylinder fitting |
| TreePartNet [3] | Branch/joint components | Component assembly | No | Component reconstruction |
| Smart-Tree [4] | Medial-axis skeleton | Skeleton construction | No | Medial-axis regression |
| TreePoinTr [5] | Completed points | Implicit in point set | No explicit graph posterior | Point generation |
| DiffTS [6] | Skeleton | Minimum spanning tree | Diffusion samples | Node positions |
| **SkTopoFormer** | **Attributed graph posterior** | **Directed skein contraction** | **Explicit** | **Boundary-constrained curves** |

## 3 Problem formulation

Let $P = \{(p_i, f_i)\}_{i=1}^{N}$ denote a segmented individual-tree scan, with $p_i \in \mathbb{R}^3$ and optional acquisition or appearance features $f_i$. The root is localized near the ground; root uncertainty can be represented by a finite set of root candidates. A scan may contain foliage and residual clutter. A visibility description $V$ is either a collection of registered beam origins and returns, or an unknown flag when only coordinates are available. Absence of a point is not evidence of empty space without a sensor model.

**Definition 1 — Attributed woody tree.** A tree $T = (G, C, R, A)$ consists of a rooted directed arborescence $G = (U, E, r)$, regular piecewise differentiable centerlines $C = \{c_e : [0,1] \to \mathbb{R}^3\}$, positive radius profiles $R = \{r_e : [0,1] \to \mathbb{R}_{>0}\}$ and attributes $A$ comprising biological axis identity, branching order and visibility. Each $e = (u, v)$ satisfies $c_e(0) = x_u$ and $c_e(1) = x_v$.

Here a vertex corresponds to a root, junction or terminal, or to an explicitly marked computational subdivision. The tree is canonically reduced by contracting degree-two subdivision vertices that carry no independent biological event. We retain physical whorls as multivalent vertices rather than confusing auxiliary binary decomposition with a sequence of true attachments. Branch axes are directed paths connected by continuation labels; branch order increases only upon lateral departure. A fork does not require that the child with greatest vertical component is the main axis.

A local tube is represented by $s_e(u, \phi) = c_e(u) + r_e(u)\left(n_e(u)\cos\phi + b_e(u)\sin\phi\right)$, using a rotation-minimizing frame $(n_e, b_e)$ normal to the tangent. The solid union may require blending at junctions; centerline continuity alone is not a guarantee of a watertight mesh. The forward acquisition model $p(P, V \mid T, \eta)$ depends on nuisance variables $\eta$ (foliage, sensor pose, density and measurement noise). We factor the conditional model as

$$p_\theta(G, C, R, A \mid P, V) = p_\theta(G, A \mid P, V) \cdot p_\theta(C, R \mid G, A, P, V). \tag{1}$$

The first term is supported on finite candidate graph states, the second on continuous geometry. The objective is to estimate topology marginals and a geometry distribution conditional on each retained topology, rather than to average incompatible graphs. Completely invisible lateral subtrees are not uniquely identifiable from the scan; their existence is necessarily prior-dependent. For a scan $P$ and distinct trees $T_1, T_2$ with equal likelihood, the posterior odds reduce to the prior odds.

**Table 2.** Principal notation.

| Symbol | Meaning |
| --- | --- |
| $P, V$ | Scan and optional visibility metadata |
| $G, C, R, A$ | Graph, curves, radii and attributes |
| $F_i, b_i$ | Fragment and boundary port |
| $D_{ih}, \mathcal{H}_i$ | Local diagram and hypothesis set |
| $\mathcal{B}, \xi$ | Typed boundary and connectivity state |
| $u_i, v_{ij}$ | Unary and interaction log potentials |
| $\Gamma, \chi$ | Gluing map and admissibility indicator |
| $Z, \Psi$ | Partition function and weighted diagram sum |
| $K, H, w$ | Beam width, local alternatives and interface width |

# 4 Directed attributed skein calculus

## 4.1 Boundary spaces and resolution generators

For a finite spatial region $\Omega_i$, its interface $\mathcal{B}_i$ is a finite ordered list of ports with persistent IDs, positions, tangents, radius distributions and direction labels. A port label also permits an inactive state when a detected fragment is clutter. A local diagram is a finite directed forest embedded in $\Omega_i$, with optional latent vertices, compatible with $\mathcal{B}_i$. Its boundary state records active ports, directions, component partition, directed reachability among ports, parent counts, and whether each component contains the global root. Rootless components may remain open at intermediate steps. Auxiliary geometry may be represented symbolically in the local state and decoded later.

**Definition 2 — Arboreal skein space.** For a fixed boundary $\mathcal{B}$, let $\mathscr{D}_{\mathcal{B}}$ be the finite set of labelled candidate diagrams modulo exact geometry-preserving subdivision equivalence. The free real vector space $\mathscr{S}_{\mathcal{B}} = \mathbb{R}\langle \mathscr{D}_{\mathcal{B}} \rangle$ has these diagrams as basis elements. A weighted diagram is $\Psi = \sum_{D \in \mathscr{D}_{\mathcal{B}}} a_D[D]$, with $a_D \geq 0$ for inference.

An unresolved observational generator $U_i$ is expanded as

$$[U_i] \mapsto \Psi_i = \sum_{h \in \mathcal{H}_i} \exp\left(u_i(h)\right)[D_{ih}]. \tag{2}$$

In the symbolic extension of the space containing unresolved generators, this defines a linear relation $[U_i] - \Psi_i = 0$ at fixed observation-conditioned coefficients. These coefficients are potentials, not calibrated probabilities. Different physical branching configurations remain distinct basis states. Equivalence is restricted to representation changes that preserve labelled branch axes, geometry and biological junctions.

The elementary repertoire (Figure 2) includes a bridge between two ports, a fork with a latent junction, disconnected strands crossing in projection, a multivalent attachment, a natural termination, a bounded hidden subtree and a null fragment. Null and terminal generators preserve typed interfaces by setting unused ports inactive only where that is an admissible state. A latent subtree with no observed distal port is generated under a finite branch-count and depth budget. For a one-input, three-output boundary, the three labelled binary topologies and a true multifurcation are distinct hypotheses. Unlike an associative multiplication, reassociation cannot identify distinct physical parentage. Nonplanar embeddings are allowed; no over/under relation from a knot invariant is assumed.

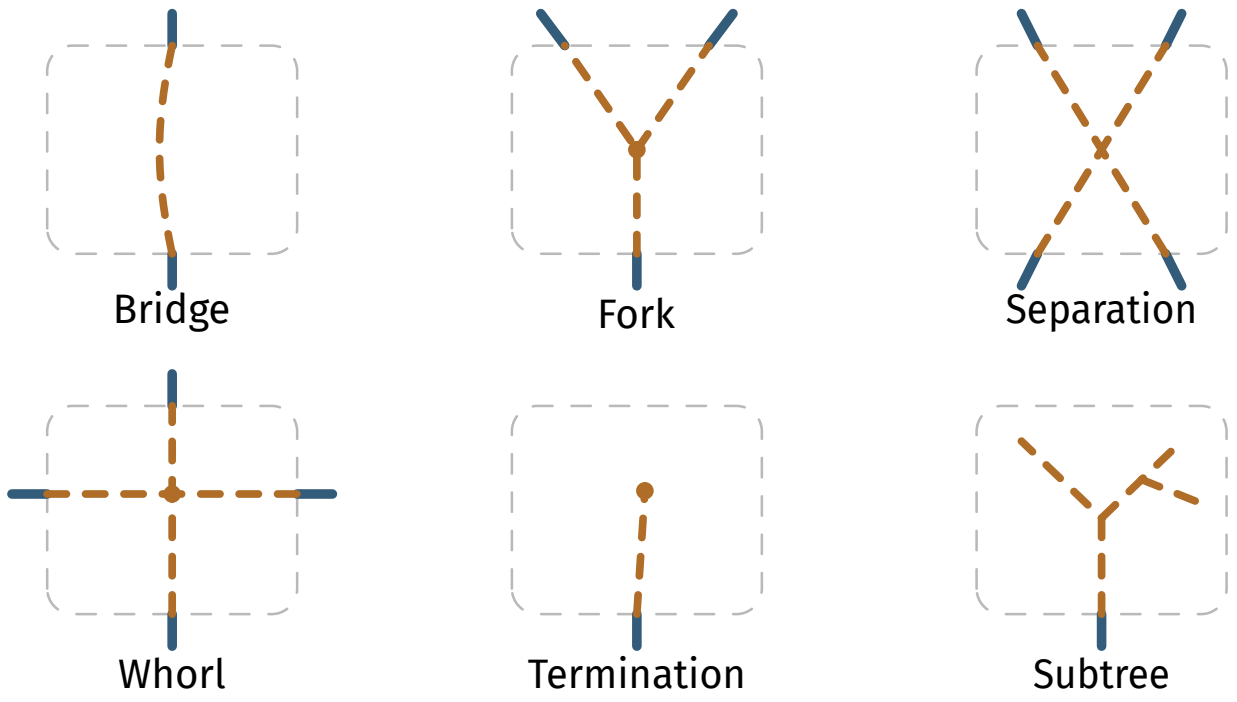

**Figure 2.** Local directed skein generators. Solid strands are observed interfaces; dashed strands represent candidate hidden geometry. Each admissible alternative preserves its own typed external boundary.

## 4.2 Gluing and admissibility

For disjoint interiors and compatible matched interfaces, define a bilinear gluing map

$$\Gamma_{ij} : \mathscr{S}_{\mathcal{B}_i} \otimes \mathscr{S}_{\mathcal{B}_j} \to \mathscr{S}_{\mathcal{B}_{ij}}, \tag{3}$$

where $\mathcal{B}_{ij}$ consists of the unmatched external ports. Gluing identifies persistent port IDs and merges the incident directed strands. A discrete compatibility test rejects direction conflicts, multiple parents, directed or undirected cycles, or a component sealed without access to the root. Rootless open components are retained. Geometry compatibility is represented by factors, not by merging distinct physical configurations into a single average. Explicit tree-axis labels are preserved along continuing strands. Final admissibility $\chi(G)$ is one exactly for a rooted arborescence covering the mandatory observed components, with all optional active vertices reachable from the root. Let $z_v \in \{0,1\}$ denote active vertices and $x_{uv} \in \{0,1\}$ selected edges. The constraints

$$z_r = 1, \qquad x_{uv} \le z_u, z_v, \qquad \sum_u x_{ur} = 0, \tag{4}$$

$$\sum_u x_{uv} = z_v \quad (v \ne r), \tag{5}$$

$$\ell_v \ge \ell_u + 1 - M(1 - x_{uv}) \tag{6}$$

with integer ranks $0 \le \ell_v < |U|$, $M = |U|$, ensure unique parentage and exclude cycles. Every active nonroot vertex has a parent; tracing parents terminates at the root. These ranks are graph-theoretic, not physical height.

### 4.3 State sum and posterior

For local choices $h = (h_1, \ldots, h_m)$, let $G_h$ be their canonical composition. Define

$$S_\theta(h) = \sum_i u_i(h_i) + \sum_{(i,j) \in E_I} v_{ij}(h_i, h_j), \tag{7}$$

$$Z = \sum_h \chi(G_h) \exp S_\theta(h), \tag{8}$$

$$p_\theta(G \mid P, V) = Z^{-1} \sum_{h:\, G_h = G} \chi(G_h) \exp S_\theta(h). \tag{9}$$

This distribution requires $Z > 0$. A fallback state reports unresolved connectivity when no admissible candidate survives; it is not treated as a biological graph. Duplicate computational decompositions should not multiply the probability of a physical topology: within a fixed partition each physical state has a canonical hypothesis tuple, or an explicit multiplicity correction is applied. The sum over tuples is appropriate for genuinely distinct latent assignments rather than accidental duplicate encodings. Marginals are obtained by summing weights over all graphs containing a queried edge or event.

### 4.4 Interface contraction and complexity

A sparse table $S_i(\xi_i)$ sums local weights for identical interface states $\xi_i$. A contraction of two subregions is

$$S_{ij}(\xi) = \sum_{a,b:\, g(a,b) = \xi} S_i(a) S_j(b) K_{ij}(a, b), \tag{10}$$

where $g$ updates connectivity using a union-find structure and directed reachability, and $K$ includes factors assigned to that contraction. Distinct internal topologies with identical interfaces can be merged for scalar partition sums only when all remaining factors depend solely on the retained interface; backpointers or expectation semirings retain quantities needed for marginals and graph decoding. A tree decomposition of the interaction hypergraph with width $w$ gives $O(mH^{w+1})$ time for ordinary factors of cardinality $H$; the augmented connectivity-state space additionally grows with the number of active ports (at least partition-dependent, bounded by a Bell-number factor for component partitions alone). The proposed implementation uses bounded-width local contraction followed by a beam of canonical partial graphs. It is not claimed to yield exact posteriors for general large graphs. We report beam sensitivity and mass retention on small problems where exact enumeration is possible.

## 5 SkTopoFormer architecture

### 5.1 Multiscale geometric encoder

Figure 3 presents the network. For each point, local features comprise relative coordinates, covariance eigenvalues, density and optional intensity and surface normal. The encoder uses hierarchical point attention over $k$ nearest neighbors with voxel pooling and skip interpolation. At level $l$, a point feature is updated by

$$a_{ij}^l = \operatorname{softmax}_{j \in N_i} \left( \frac{(W_q h_i)^\top (W_k h_j)}{\sqrt{d}} + b_l(p_j - p_i) \right), \tag{11}$$

$$h_i^{l+1} = h_i^l + W_o \sum_{j \in N_i} a_{ij}^l \left( W_v h_j + g_l(p_j - p_i) \right), \tag{12}$$

with pre-normalization and a residual feed-forward block. An auxiliary head predicts wood probability $q_i$, offset $\delta_i$ to the medial axis, unit tangent $t_i$, positive radius $\hat{r}_i = \operatorname{softplus}(a_i) + r_{\min}$ and a heteroscedastic uncertainty. The axis sample is $s_i = p_i + \delta_i$. Tangents are supervised as unoriented axes initially; $1 - |t_i^\top t_i^*|$ avoids arbitrary sign penalties.

Root-relative height, local tangent projections and radial coordinates enter the geometric features. With gravity fixed, the model is designed for translation and yaw augmentation; the generic MLP encoder is not claimed to be exactly SE(3)-equivariant.

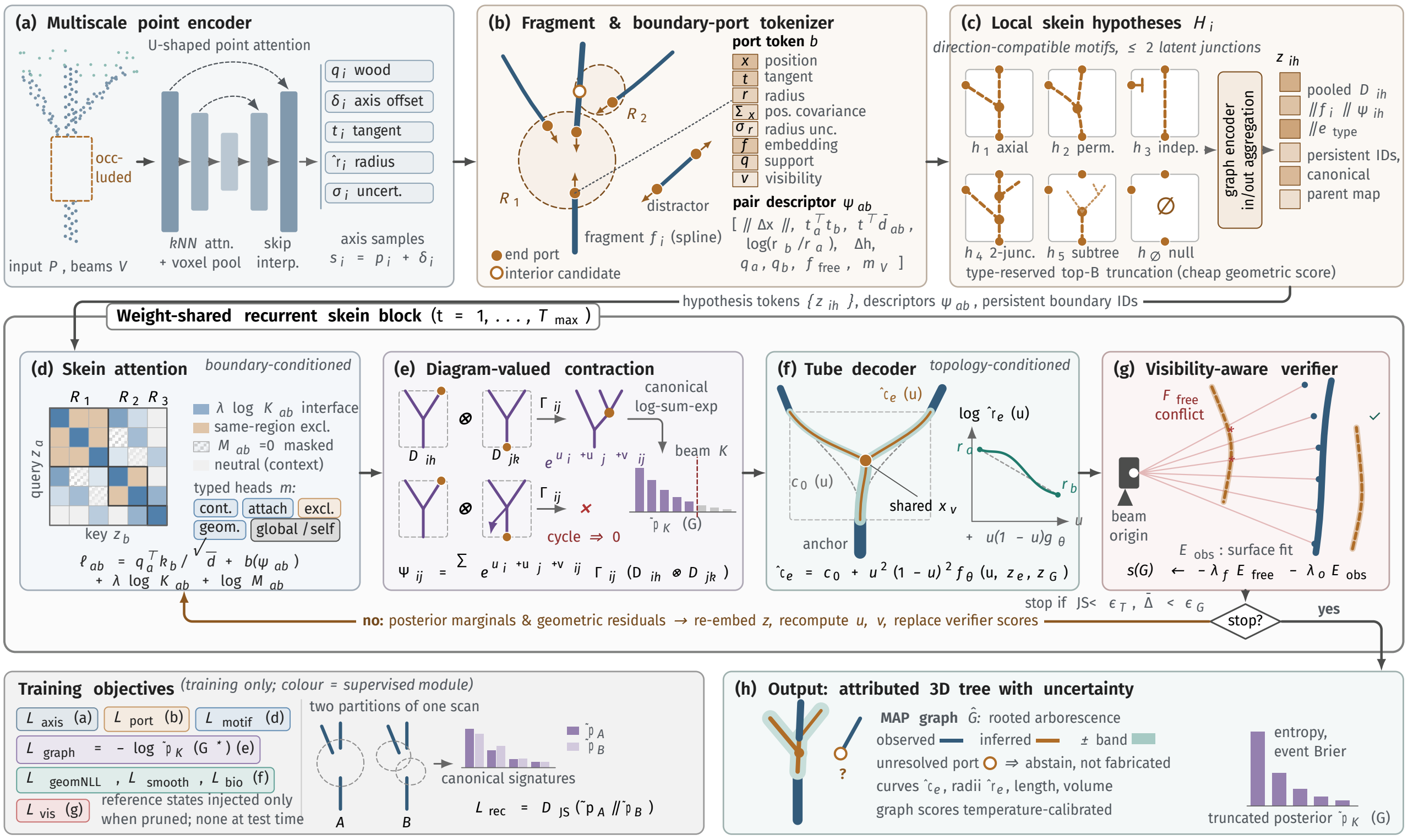

**Figure 3.** Architecture of **SkTopoFormer**. The encoder and fragment tokenizer generate typed interfaces. A weight-shared skein block alternates hypothesis attention, constrained composition, continuous decoding and observational verification.

## 5.2 Fragment and boundary-port tokenization

Axis samples with high wood confidence form small connected components using local proximity, tangent agreement and radius compatibility. Candidate fragment links are accepted only within locally unambiguous neighborhoods; junction-like or uncertain regions are cut to create interfaces. A fragment is fitted by a short spline and pooled features $f_i$; its endpoint port $b = (x, t, r, \Sigma_x, \sigma_r, f, q, v)$ comprises position, oriented tangent candidate, radius, uncertainty, embedding, support and visibility. When an attachment could occur along an observed fragment, candidate interior ports are inserted at high junctionness locations, without changing biological topology until selected. Each undirected fragment admits both orientations until root context resolves its direction. Direction labels indicate flow away from the root, not increasing vertical height. Candidate regions are constructed by clustering nearby ports and junction candidates. Regions have disjoint uncertain interiors, with observed fragments shared only through persistent boundary IDs. For every port pair, use a descriptor

$$\psi_{ab} = \left[ \|x_b - x_a\|,\ t_a^\top t_b,\ t_a^\top \bar{d}_{ab},\ t_b^\top \bar{d}_{ab},\ \log(r_b/r_a),\ \Delta h,\ q_a,\ q_b,\ f_{\text{free}},\ m_V \right], \tag{13}$$

where $\bar{d}_{ab}$ is the normalized displacement, $f_{\text{free}}$ is the ray-derived free-space compatibility when available, and $m_V$ is its validity mask. Distance gates scale with local radius and local sampling resolution, with a larger gap-retrieval radius to avoid excluding severely occluded continuations. Candidate recall, the fraction of reference motifs represented in the library before ranking, is evaluated separately. A missing reference hypothesis is not silently treated as a negative example.

## 5.3 Hypothesis generation and embedding

For a region with $k$ ports, enumerate directed forest motifs with at most two latent junctions, plus a bounded recursive subtree proposal for unanchored growth. The repertoire includes all direction-compatible permutations up to the candidate budget, independent paths, and null states. Each candidate is assigned persistent vertex and edge IDs, a canonical parent map and an initial geometric realization. A graph encoder aggregates port features along the motif’s internal arcs:

$$g_v^{l+1} = \mathrm{MLP}_l\left( g_v^l \,\Big\|\, \sum_{u \to v} W_l g_u^l \,\Big\|\, \sum_{v \to w} U_l g_w^l \right), \tag{14}$$

$$z_{ih} = W_z \left[ \mathrm{Pool}_{v \in D_{ih}} \, g_v^L \,\|\, f_i \,\|\, \psi_{ih} \,\|\, e_{\mathrm{type}} \right]. \tag{15}$$

The separate incoming and outgoing aggregators preserve orientation. Canonical sorting uses persistent port IDs, not arbitrary token sequence. Motif geometry descriptors include total proposed length, maximum curvature, estimated attachment radius and visibility compatibility. A null candidate carries an explicit inactive-fragment flag. Candidate truncation ranks hypotheses by a cheap geometric score, reserving slots for each motif type so that local priors cannot eliminate all alternatives of a topology class. For long gaps the generator may fail; the unresolved output communicates this failure rather than constructing an arbitrary connecting branch.

## 5.4 Boundary-conditioned skein attention

Each hypothesis is a distinct token. For $a = (i, h)$ and $b = (j, k)$, define a soft compatibility $K_{ab}$ based on matching typed interfaces. For a shared continuation port,

$$\log K_{ab} = -\frac{\|x_a - x_b\|^2}{2\sigma_x^2} - \frac{1 - t_a^\top t_b}{\sigma_t^2} - \frac{(\log r_a - \log r_b)^2}{2\sigma_r^2}. \tag{16}$$

Uncertainties can be combined from the two ports to scale the residuals. For nonadjacent regions this term is neutral, and contextual attention uses relative location and hierarchy features. A hard mask $M_{ab}$ excludes only structurally incompatible interface matches. Competing alternatives within a region interact through a separate within-region attention head, so mutual exclusion is not confused with impossibility of exchanging information.

$$\ell_{ab}^{(m)} = \frac{(W_q^m z_a)^\top W_k^m z_b}{\sqrt{d_m}} + b_m(\psi_{ab}) + \lambda_m \log(K_{ab} + \epsilon) + \log M_{ab}, \tag{17}$$

$$\tilde{z}_a = z_a + W_o \,\Big\|_{m=1}^{H_a} \sum_b \mathrm{softmax}_b\left(\ell_{ab}^{(m)}\right) W_v^m z_b. \tag{18}$$

A self token or global context token is always available to avoid all-masked rows. Attention heads emphasize continuation, attachment, exclusion, geometry and global context using different learned biases; semantic specialization is encouraged, not guaranteed. Attention weights are feature-routing coefficients, distinct from graph posterior probabilities.

Unary scores $u_i(h) = w_u^\top \tilde{z}_{ih}$ and pairwise scores $v_{ij}(h, k) = \mathrm{MLP}_v(\tilde{z}_{ih} \,\|\, \tilde{z}_{jk} \,\|\, \psi_{ih,jk})$ feed the structured inference layer. Pairwise factors are assigned once to a sparse interaction graph built from shared interfaces and nearby potentially conflicting branches. Long-range interactions are mediated by attention and rootedness rather than by a dense quadratic factor graph. The geometry verifier subsequently replaces its own additive score term instead of repeatedly adding the same evidence.

## 5.5 Diagram-valued contraction and recoupling

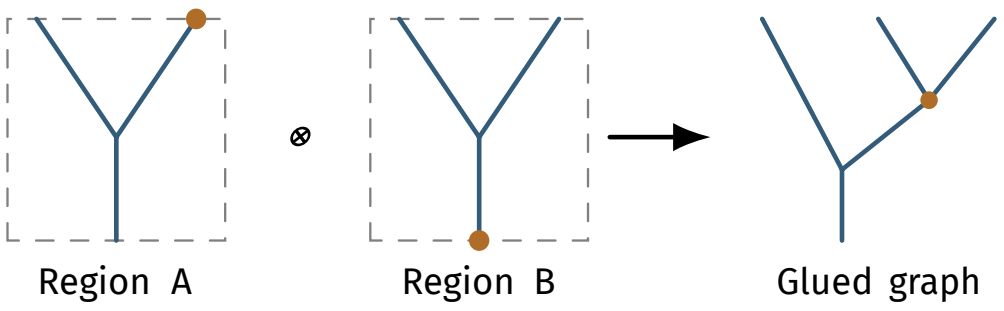

**Figure 4.** Skein contraction. Local alternatives are combined by shared boundary IDs and directed connectivity. Incompatible configurations are assigned zero weight; a partial rooted forest is retained until its remaining interfaces close.

Attention produces updated potentials, whereas the contraction operator produces weighted physical diagrams (Figure 4). The two operations are deliberately separated: standard vector attention cannot itself guarantee that its average corresponds to a graph. For an interface-compatible pair we compute

$$\Psi_{ij} = \sum_{h,k} e^{u_i(h) + u_j(k) + v_{ij}(h,k)} \Gamma_{ij}\left([D_{ih}] \otimes [D_{jk}]\right). \tag{19}$$

Invalid compositions contribute zero. Canonical partial graphs are aggregated using log-sum-exp, with root flags and parent information retained. Beam pruning occurs only after canonical aggregation. For each completed state we retain a graph, its log weight and the correspondence of generated edges to ports. Normalized weights over the retained states define a truncated posterior $\tilde{p}_K$; this is not a calibrated estimate of the mass outside the beam. On small instances, exact enumeration supplies the retained-mass diagnostic $Z_K/Z$.

An alternative spatial partition can split an observed strand or reassign local junction neighborhoods. For two partitions $A, B$ of the same input we map their candidate posteriors to a common dictionary of canonical boundary-labelled graph signatures; an explicit other/unresolved bin collects unmatched candidates. A signature contains the root, parent map on persistent observed axes, latent-junction incidence and branch-count labels. Distinct latent geometric configurations remain available to the conditional decoder. The recoupling loss

$$\mathcal{L}_{\text{rec}} = D_{\text{JS}}\left(\tilde{p}_A \parallel \tilde{p}_B\right) \tag{20}$$

penalizes disagreement between computational decompositions of the same observation; it does not identify biologically different binary branching topologies. Recoupling addresses the harder case where the encoder and candidate generator change with partition boundaries.

## 5.6 Topology-conditioned tubular decoder

For each retained graph, a graph-conditioned decoder predicts one position $x_v$ per latent junction, shared by all incident curves. A bounded displacement from a weighted mean of incident port positions initializes the junction. For an inferred edge connecting two ports, define a cubic Hermite reference curve $c_0(u)$ with endpoints $x_a, x_b$ and endpoint tangent vectors $m_a, m_b$. The learned residual is

$$\hat{c}_e(u) = c_0(u) + u^2(1 - u)^2 f_\theta(u, z_e, z_G). \tag{21}$$

The MLP is differentiable in $u$. Tangents at a true lateral junction are edge-specific; smoothness is enforced only on axial continuations, not across all child branches. A single-anchor continuation predicts distal position and tangent conditioned on the observed parent, with a length prior and a termination probability. Fully hidden subtrees are generated by a bounded recursive fork/stop head whose samples become candidate diagrams before final admissibility testing. No unanchored geometry is presented as observed.

The radius head predicts

$$\log \hat{r}_e(u) = (1 - u)\log r_a + u \log r_b + u(1 - u)\, g_\theta(u, z_e, z_G), \tag{22}$$

which preserves positive endpoint radii. Unanchored endpoint radii are predicted via softplus. Conditional geometric uncertainty is represented by diagonal Gaussian control-point residuals and log-normal radius residuals; endpoint anchors with uncertainty are sampled jointly to preserve shared junction coordinates. Arc length is computed numerically, and volume is approximated by $\int_0^1 \pi r_e(u)^2 \|c_e'(u)\|\, du$; a junction-overlap correction is required when reporting solid union volume.

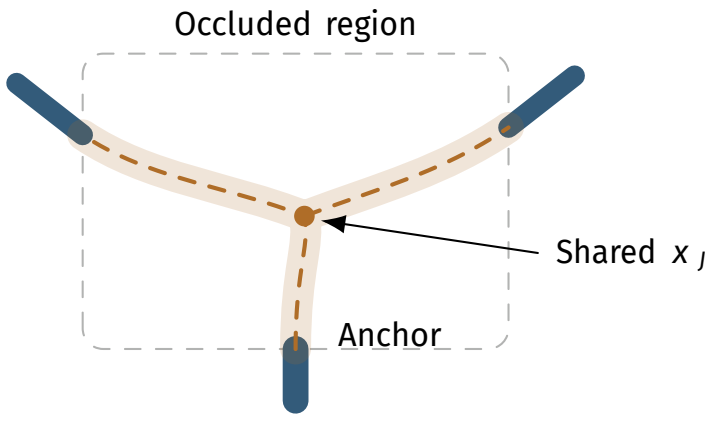

**Figure 5.** Topology-conditioned geometry. A latent junction is decoded once and shared by incident curves. The Hermite-plus-residual formulation enforces endpoint position and continuation-tangent constraints.

## 5.7 Visibility-aware verification and recurrence

With registered beam origins and returns, define $F_{\text{free}}(x)$ as confidence that an opaque surface at $x$ contradicts the observed beam path. Beam tubes are truncated before the return by a noise margin and weighted by beam divergence, acquisition range and return reliability. For the decoded hidden surface $S_h$ use

$$E_{\text{free}}(G) = \frac{\int_{S_h} F_{\text{free}}(x)\, dA}{\max(|S_h|, \epsilon)}. \tag{23}$$

For XYZ-only input the term is disabled, not replaced by a penalty on all unsampled voxels. Observed points are compared with predicted visible woody surfaces using a robust nearest-surface distance; the reverse distance is limited to reliably visible predicted surface. Clutter points are weighted by woody confidence. For each retained candidate graph the verifier assigns an additive score $-\lambda_f E_{\text{free}} - \lambda_o E_{\text{obs}}$. The recurrent block updates local embeddings with posterior marginals and candidate geometric residuals, recomputes unaries/interactions and replaces verifier scores. Its weights are shared across iterations. With identical fixed evidence, recurrence is a refinement algorithm rather than sequential Bayesian accumulation of independent measurements.

The stopping rule requires stable canonical graph marginals (JS divergence below $\epsilon_T$), stable geometry (mean matched-curve displacement below $\epsilon_G$) and no candidate-set change for two consecutive iterations; otherwise terminate at $T_{\text{max}}$. Stability does not guarantee correctness. The architecture returns both a MAP graph (if admissible candidates survive) and a truncated posterior; if not, it returns the observed fragments with unresolved ports.

**Algorithm 1** Recurrent skein inference

**Input:** point cloud $P$, optional visibility $V$, beam $K$, budget $T_{\text{max}}$

$F, \mathcal{B} \leftarrow$ encode and tokenize $P, V$
$\mathcal{H} \leftarrow$ generate typed local diagrams
**for** $t = 1, \ldots, T_{\text{max}}$ **do**
  Update hypothesis embeddings via (18)
  Compute unary and interaction potentials
  Contract compatible diagrams; canonicalize, prune to $K$
  Decode curves, radii and latent junctions for retained graphs
  Replace geometry and visibility verification scores
  Normalize surviving graph weights; compute marginals
  **if** convergence criteria hold **then**
    **break**
  **end if**
**end for**
**return** MAP graph, posterior, conditional geometry, unresolved ports

# 6 Learning and uncertainty

## 6.1 Supervised and weakly supervised objectives

The training objective combines point-level geometry, local topology, global structure, geometric completion and decomposition consistency. Each loss is averaged over eligible observations rather than over all batch elements, with a mask for unavailable targets. Reference graphs are canonically simplified prior to supervision. For each wood point with a reliable closest reference segment, supervise medial-axis offset, tangent and log-radius:

$$\mathcal{L}_{\text{axis}} = \text{mean}_i \left[ \rho(\delta_i - \delta_i^*) + \lambda_t \left( 1 - |t_i^\top t_i^*| \right) + \lambda_r \rho(\log \hat{r}_i - \log r_i^*) \right] + \lambda_w \, \text{BCE}(q_i, q_i^*), \tag{24}$$

where $\rho$ is a Huber penalty. Ambiguous closest-cylinder labels at junctions are excluded from pointwise tangent supervision. For reference-compatible local motifs $\mathcal{H}_i^*$, the local objective is

$$\mathcal{L}_{\text{motif}} = -\text{mean}_{i:\, \mathcal{H}_i^* \neq \varnothing} \log \frac{\sum_{h \in \mathcal{H}_i^*} e^{u_i(h)}}{\sum_{h \in \mathcal{H}_i} e^{u_i(h)}}. \tag{25}$$

If the generator omits the reference motif, a separate candidate-retrieval loss supervises port retrieval and latent-junction proposals. The omission is counted in candidate recall; a zero-probability target is not silently dropped from evaluation.

Global supervision uses $-\log \tilde{p}_K(G^*)$ when the reference canonical topology is in the candidate beam. During training, reference-compatible states are injected when representable but pruned, and competing states are selected using the current model; the resulting loss is a contrastive restricted-partition objective, not the exact likelihood over all possible trees. During evaluation no reference state is injected. Discrete proposal selection and pruning are non-differentiable. Gradients pass through selected log potentials, log-sum-exp contractions and differentiable geometry, with the selected candidate set held fixed within an update. A separate port-pair classification loss and parent-assignment loss provide supervision even when full graph matching fails.

Geometry supervision matches predicted and reference axes by a one-to-one assignment using attachment and curve distance, followed by normalized arc-length resampling. For matched hidden sections $\mathcal{M}_h$,

$$\begin{aligned} \mathcal{L}_h = \text{mean}_{(e,f) \in \mathcal{M}_h} \int_0^1 \rho\left( \hat{c}_e(s) - c_f^*(s) \right) ds + \lambda_{hr} \text{mean}_{(e,f)} \int_0^1 \rho\left( \log \hat{r}_e - \log r_f^* \right) ds \\ + \lambda_{\text{miss}} n_{\text{miss}} + \lambda_{\text{false}} n_{\text{false}}. \end{aligned} \tag{26}$$

The last two terms define assignment costs and discrete penalties; gradients for missed/false candidates are supplied by motif existence and retrieval losses. Counts are normalized by the reference axis count in implementation. Visibility-masked point-to-surface consistency is used for real data with no reliable detailed graph. The biological prior penalizes $\left(r_p^\gamma - \sum_j r_j^\gamma\right)^2$ normalized by $(r_p^\gamma + \epsilon)^2$ at reliable junctions, with $\gamma$ fixed at two in the base configuration and an optional fitted value in sensitivity analysis. The outgoing continuation is included. Curvature and taper penalties are soft, since unusual stem shapes and local radius increases can be genuine.

The total loss is

$$
\begin{aligned}
\mathcal{L} = \quad & \lambda_a \mathcal{L}_{\text{axis}} + \lambda_m \mathcal{L}_{\text{motif}} + \lambda_g \mathcal{L}_{\text{graph}} + \lambda_p \mathcal{L}_{\text{port}} + \lambda_h \mathcal{L}_h \\
& + \lambda_d \mathcal{L}_{\text{geomNLL}} + \lambda_c \mathcal{L}_{\text{rec}} + \lambda_v \mathcal{L}_{\text{vis}} + \lambda_b \mathcal{L}_{\text{bio}} + \lambda_s \mathcal{L}_{\text{smooth}}.
\end{aligned}
\tag{27}
$$

The conditional geometry NLL uses an uncertainty floor to prevent arbitrarily small variances. The visible-surface term and free-space term are computed separately; all invalid visibility channels are masked.

## 6.2 Topology and geometry uncertainty

For a branch-existence event defined by persistent port or matched-axis identity, $q_e = \sum_{G:\, e \in G} \tilde{p}_K(G)$ is a marginal of the truncated posterior. The uncertainty of a continuous quantity $Y$ defined in all states (e.g., total woody length) obeys

$$
\operatorname{Cov}(Y \mid P) = \mathbb{E}_G\left[\operatorname{Cov}(Y \mid G, P)\right] + \operatorname{Cov}_G\left[\mathbb{E}(Y \mid G, P)\right]. \tag{28}
$$

The first term captures conditional geometry uncertainty and the second topology-induced uncertainty. For a branch-specific shape, report its existence probability separately from conditional geometry intervals; assigning an arbitrary curve to a nonexistent branch is inappropriate. Posterior entropy $-\sum_G \tilde{p}_K(G) \log \tilde{p}_K(G)$ measures ambiguity within the retained set only. Calibration uses temperature scaling of graph scores on the validation split [24], with branch-event Brier score and risk–coverage curves [25]. Calibration can fail under domain shift and cannot recover omitted hypotheses; candidate recall and beam sensitivity are reported alongside it.

# 7 Experimental design

## 7.1 Data sources and reference quality

The evaluation uses three complementary data sources (Table 3). BioDiv-3DTrees [8] contains 4,952 individual-tree records from 19 species, including 3,386 QSM/graph pairs for 14 broadleaf species. Its public labels identify 1,925 QSMs satisfying the published DBH, height and crown-projection-area validation criteria. These checks are tree-level and do not establish branch-level correctness. The primary topology track restricts reference targets to this validated subset and evaluates all 3,386 in a sensitivity track. Original TLS and ULS files remain grouped by physical tree ID. TLS-only input is used for the primary task; ULS and fused input form separate sensor-transfer tracks. The reference is a QSM-derived graph, so results on this corpus measure agreement with that structural reference.

BRANCH3D [6] contains 280 orchard trees scanned ten times across a growing season, together with corresponding reference skeletons. The natural-occlusion track uses the published split and verifies that physical tree IDs do not overlap across partitions. If the supplied split violates this condition, a group-wise split is used and reported separately from the official benchmark. Skeletons provide centerlines and connectivity, but radius or volume metrics are excluded unless corresponding radius labels exist. Changes in pruning or growth between acquisitions are not treated as occlusion; noncorresponding branches are excluded from longitudinal matching or assessed as temporal changes. For the additional natural-occlusion metrics, reference segments are labelled unsupported when no reliable woody return lies within the local radius plus a fixed scan-registration tolerance along a contiguous interval; the tolerance and minimum interval length are fixed on validation data. This is an operational missing-support definition, not proof of physical occlusion, and is evaluated only on temporally corresponding skeletons.

The tropical BCI deposit [9] contains wood and leaf point clouds for 201 trees and QSMs for 176; the 176 paired trees constitute the external reference cohort, subject to file integrity and registration checks. No tropical test data are used for training, threshold selection or model calibration. The BCI external track applies the same graph-directed deletion at 30% target hidden length to its registered woody point clouds; the unmodified scans provide a separate full-reference reconstruction check.

**Table 3.** Public data sources and evaluation scope. Counts in the first two numeric columns are published dataset counts; eligible experimental counts depend on the manifest and reference-quality checks.

| Dataset | Published scope | Structural references | Reference type | Evaluation role | Persistent identifier |
| --- | --- | --- | --- | --- | --- |
| BioDiv-3DTrees | 4,952 trees; 19 species | 3,386; 1,925 validated | TLS/ULS QSM and graph | Forest training and test | [8], [26] |
| BRANCH3D | 280 trees; 10 sessions | Corresponding skeletons | Repeated orchard scans | Natural occlusion | [6] |
| BCI | 201 trees | 176 QSMs | Tropical wood/leaf TLS | External transfer | [9] |

## 7.2 Partitioning and preprocessing

BioDiv uses an approximately 70/15/15 group split by forest plot, with species composition balanced as far as group separation permits. Site and physical-tree identifiers, not augmented crops or scan files, are the sampling units. The deterministic split procedure sorts group IDs, initializes a seeded permutation (seed 2026), then assigns groups to minimize squared deviation from target split sizes and species proportions; ties are broken lexicographically. All occlusion realizations, reference representations and paired sensors of one tree stay in the same split. The manifest records actual counts (Table 4); no published corpus count is represented as the number of successfully processed scans. Reference filters and point-cloud cleaning decisions are fixed before examining test scores. The BRANCH3D model adaptation track uses only its training and validation splits; a separate frozen-transfer track applies the BioDiv model without adaptation.

Coordinates are translated to the estimated root and divided by a tree-specific scale derived from observed height (with a lower bound of 1 m); all metric predictions are converted back to meters. A reference geometry must not determine the test normalization. Use voxel-balanced random sampling of 32,768 points, retaining small-branch and boundary neighborhoods when the sample budget permits. Smaller clouds are padded with masked tokens rather than duplicate geometry; larger clouds are evaluated by overlapping point tiles with unique port IDs. Remove isolated outliers by robust local density filtering; foliage is either retained with the woody head or removed using the released wood labels in a separately identified oracle-wood track. Canonical graph construction contracts non-event degree-two vertices, checks root reachability, preserves axis labels, and computes arc-length resampling. Minimum evaluable branch length is 0.20 m and radius 0.015 m in the forest track; the orchard track uses the published skeleton protocol and a 0.05 m branch length threshold for the additional unified metrics. Sensitivity to these thresholds is assessed.

**Table 4.** Experimental manifest counts (unique physical trees).

<table>
<tr><th>Corpus / track</th><th>Train</th><th>Val.</th><th>Test</th></tr>
<tr><td>BioDiv validated</td><td colspan="3">1,925 total</td></tr>
<tr><td>BioDiv all-QSM</td><td colspan="3">3,386 total</td></tr>
<tr><td>BRANCH3D</td><td colspan="3">280 total</td></tr>
<tr><td>BCI external</td><td>0</td><td>0</td><td>176 before quality checks</td></tr>
</table>

### 7.3 Structural occlusion benchmark

BioDiv-SkeinOcc defines a reproducible derived benchmark, not a claim of independently acquired scans. For each reference axis $e$, assign nearby wood points to a cylinder/curve segment only when the nearest surface is unambiguous. Let $m_e(s) \in \{0,1\}$ indicate artificial removal of an arc-length location. Structural severity is

$$\rho_L = \frac{\sum_e \int_0^{L_e} m_e(s)\,ds}{\sum_e L_e}, \qquad \rho_J = \frac{n_{J,h}}{n_J}, \qquad \rho_B = \frac{n_{B,h}}{n_B}. \tag{29}$$

The denominator covers evaluable reference geometry; natural missingness is recorded separately. The removal operator erases points associated with selected axis intervals and corresponding local neighborhoods, without exposing reference masks to the inference network. For each tree and corruption family, deterministic masks are generated at target $\rho_L \in \{0.1,0.2,0.3,0.4,0.5\}$, within a tolerance of 0.025 where feasible; achieved severities and infeasible strata are reported. Five independently seeded realizations per severity are grouped by tree for statistical analysis. Junction masks remove a neighborhood of the shared attachment, not just its point sample. Subtree masks select nonroot axes and their descendants. At high severity an entire tree may be infeasible for a specific motif family; such cases are logged, not replaced by easier test examples.

A second track simulates ray-based occlusion by sampling a reference tubular mesh and tracing rays from registered virtual scanner positions. A first opaque intersection determines the observed surface, with configurable beam divergence and range-dependent noise. Foliage proxies create additional occlusion. Scanner poses are chosen without access to test targets beyond the simulation reference; beam metadata are supplied equally to methods supporting it. The ray track evaluates reconstruction of the simulation reference rather than claiming physically acquired ground truth. Random point dropout, density shifts and clutter are supplementary controls. Figure 6 illustrates the corruption families.

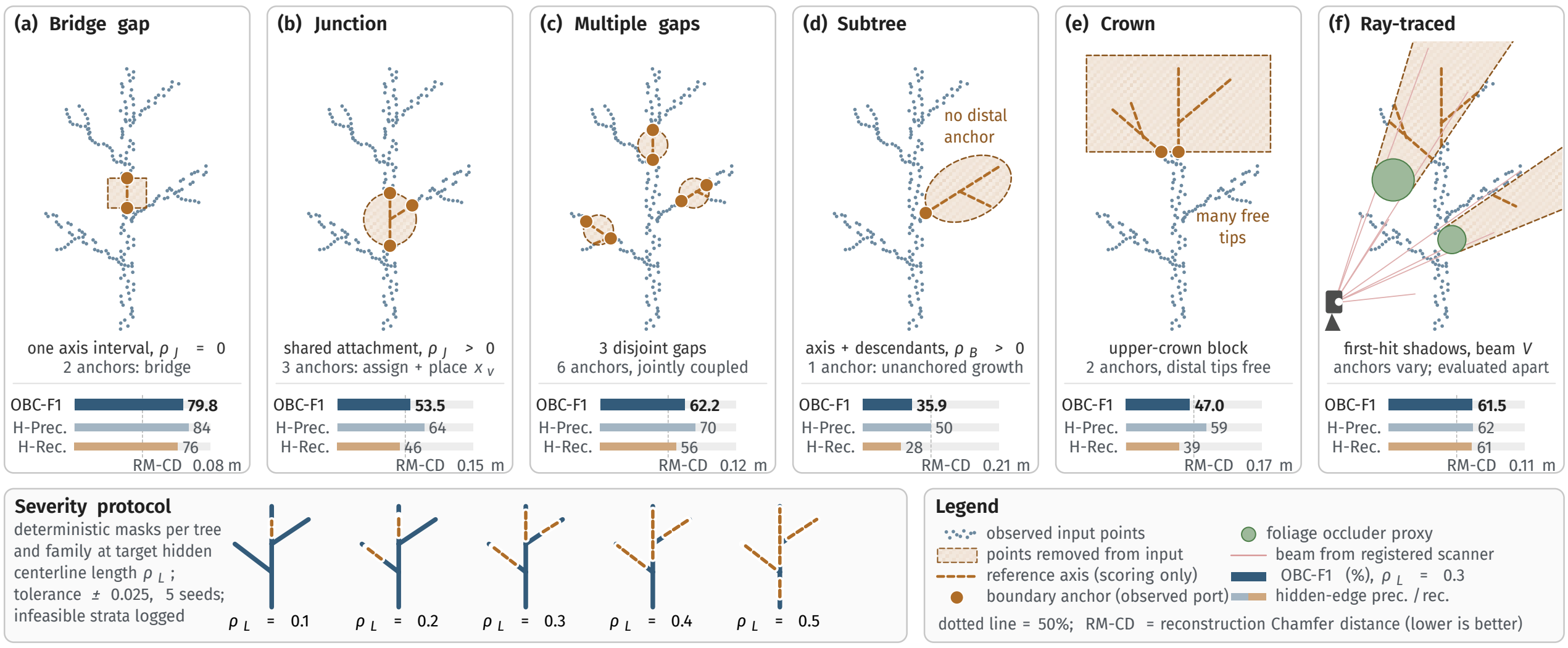

**Figure 6.** Controlled structural corruption families. Orange shaded regions indicate points removed from the input; reference geometry is retained only for scoring. Ray-based corruption uses a simulated acquisition geometry and is evaluated separately from graph-directed deletion.

### 7.4 Baselines and comparison fairness

TreeQSM [1], Treegraph [10], TreePartNet [3], Smart-Tree [4], TreePoinTr [5] and DiffTS [6] cover geometric, neural and generative alternatives. SK-TreePCN [16] is included when a reproducible implementation can be established; otherwise its published results are discussed without mixing incomparable protocols. The central controlled baseline is a matched-width graph transformer with the same point encoder, fragment candidates, geometric decoder and training data, but independent parent logits and constrained maximum-weight arborescence selection instead of skein motifs and contraction. A second baseline uses identical motif candidates and a standard factor graph with local MAP selection, isolating the effect of recoupling and boundary-state composition. For point-set outputs, a fixed common skeleton extractor is fitted on validation data and applied before computing topology metrics; native geometry and postprocessed graph scores are distinguished. For skeleton-only models, radius and volume entries are not applicable unless a common radius fitting step is used and labelled.

## 7.5 Implementation and execution environment

The target execution platform is a single NVIDIA DGX Spark with GB10 Grace Blackwell processor and 128 GB coherent unified memory. Table 5 specifies the base configuration for the run manifest. An ARM64-compatible PyTorch environment with CUDA kernels is required; custom point-neighborhood and sparse kernels must be checked for GB10 support, with equivalent PyTorch fallbacks where necessary. BF16 autocast is used for neural layers, FP32 for geometric reductions and log-sum-exp, and integer operations for connectivity. Training uses AdamW [27], gradient accumulation, cosine decay and gradient clipping. Seeds 17, 29 and 43 govern model initialization and augmentation; the split seed is held fixed. Early stopping uses validation OBC-F1 with a 20-epoch patience. Hyperparameters are selected on validation data, then frozen for test evaluation. Hardware and software measurements, package versions, commit identifiers and actual seed completion are recorded in the execution manifest; the platform specification does not certify that an experiment has run.

**Table 5.** Base implementation configuration.

| Component | Setting |
| --- | --- |
| Input budget | 32,768 points; masked padding |
| Encoder scales | 4,096 / 1,024 / 256 tokens |
| Local neighborhoods | 24 nearest neighbors |
| Fragment / region budget | 512 / 128 |
| Ports / motif candidates | 6 / 16 per region |
| Latent fork budget | 2 per region; subtree depth 3 |
| Embedding / heads | 192 / 8 |
| Recurrent blocks | 6 shared-weight applications |
| Beam $K$ | 32; sensitivity 8, 16, 64, 128 |
| Curve sampling | 32 arc-length samples per edge |
| Optimizer | AdamW; LR $2 \cdot 10^{-4}$; WD $10^{-2}$ |
| Batch / accumulation | 2 trees / 8 steps |
| Training budget | 150 epochs; 5 warmup epochs |
| Halting | JS $10^{-3}$; displacement 0.01 m |
| Precision | BF16 neural; FP32 inference scores |
| Loss weights | axis 1, motif 1, graph 1, port 0.5, hidden 2, NLL 0.2, rec. 0.2, vis. 0.5, bio 0.05, smooth 0.05 |

## 7.6 Evaluation metrics

Reference and predicted canonical axes are first matched one-to-one using bipartite assignment with dummy nodes for unmatched axes. A match is geometrically eligible when discrete Fréchet distance [22] and attachment displacement meet thresholds $\epsilon_g, \epsilon_a$; forest thresholds are 0.15 m and 0.10 m, orchard thresholds 0.05 m and 0.03 m. Matching is performed without using parent correctness to prevent artificially optimizing the topology score. The main stem is anchored by the root and matched separately. An eligible pair is an occluded branch true positive only if it matches a reference hidden axis or hidden section and its parent is matched to the correct reference parent. For partially hidden branches, the curve comparison is restricted to the reference hidden interval after arc-length alignment. False positives include evaluated hidden predictions with wrong parents or geometry and unmatched inferred branches; false negatives include missing or incorrectly attached reference hidden branches. The primary metric is

$$\text{OBC-F1} = \frac{2\,TP_h}{2\,TP_h + FP_h + FN_h}. \tag{30}$$

A wrong-parent match contributes both one false positive and one false negative. For trees with no evaluable hidden target and no hidden predictions, report N/A at tree level; micro-averaging uses pooled counts and macro-averaging uses trees with defined denominators. Hidden precision and recall are reported separately to reveal hallucinations. Parent assignment accuracy is the fraction of matched nonroot axes whose matched parent is correct. Junction F1 uses one-to-one distance-tolerant matching of biological attachment vertices. Graph edit distance (GED) is normalized by the sum of reference and prediction node/edge counts with explicit unit costs for insertion/deletion; an approximate solver is identified as such. Root-to-tip path error averages absolute path length deviation for matched tips and reports unmatched tips separately.

For centerline samples $X, Y$, symmetric squared Chamfer distance is $\frac{1}{|X|} \sum_{x \in X} \min_{y \in Y} \|x - y\|^2 + \frac{1}{|Y|} \sum_{y \in Y} \min_{x \in X} \|x - y\|^2$; report its square root in meters. Uniform arc-length sampling prevents dense trunk regions from dominating. Radius MAE is computed on matched reference-supported sections only; relative woody volume error uses a common QSM volume convention. Calibration uses a fixed event universe of candidate parent edges and reference-positive missed edges (probability zero), Brier score $n^{-1} \sum_i (q_i - y_i)^2$, and binary NLL with clipping at $10^{-6}$. The latter is event NLL, not full-graph NLL. Risk–coverage reports OBC error among retained predictions as existence-confidence thresholds vary. Skein decomposition consistency (SDC) equals $1 - \text{mean}\left(D_{\text{JS}}(p_A, p_B)\right) / \log 2$ after alignment to common canonical graph labels; it must be interpreted alongside accuracy and unmatched mass.

## 7.7 Statistical analysis and resource accounting

The physical tree is the independent resampling unit, with repeated scans, masks and training seeds nested under it. For BioDiv, plot-cluster bootstrap with 2,000 replicates preserves within-plot correlations; BRANCH3D uses tree-cluster resampling and BCI uses tree-cluster resampling (site-level conclusions are limited to the available site). Report pooled micro-F1 and cluster bootstrap 95% confidence intervals, paired differences for the main comparison, and median/interquartile ranges for latency. Primary endpoints are OBC-F1 on the validated BioDiv track at 30% hidden length and parent-assignment accuracy on the BRANCH3D test track. Secondary comparisons are corrected by Holm’s procedure within metric families [28].

# 8 Experimental results

## 8.1 Forest reconstruction and controlled occlusion

Table 6 reports the main comparison on BioDiv-SkeinOcc at 30% hidden reference centerline length. OBC-F1 measures correct hidden branch geometry and parentage jointly, whereas the centerline distance measures spatial agreement without guaranteeing correct connectivity. The difference between **SkTopoFormer** and the matched graph transformer is 2.32 percentage points (95% interval: [−0.13; 4.77]); the corresponding comparison against the motif factor-graph baseline is 2.25 percentage points (95% interval: [−0.20; 4.70]). Candidate recall is 86.73%, and the fraction of test trees with a nonempty admissible posterior is 98.37%. These quantities distinguish proposal coverage from conditional ranking performance.

Figure 7 provides a multidimensional comparison of reconstruction methods, illustrating the interplay between hidden-branch precision, recall, geometric fidelity, and topological correctness under controlled structural occlusion.

**Table 6.** Primary forest benchmark at 30% hidden centerline length. F1, precision, recall and parent accuracy in percent; RM-CD and radius MAE in meters. N/A for unsupported outputs.

| Method | OBC-F1 | H-Prec. | H-Rec. | Parent acc. | Junction F1 | RM-CD | Radius MAE | nGED |
|---|---|---|---|---|---|---|---|---|
| TreeQSM | 47.6 | 60.0 | 39.5 | 70.0 | 57.5 | 0.175 | 0.025 | 0.325 |
| Treegraph | 47.6 | 60.0 | 39.5 | 70.0 | 57.5 | 0.175 | 0.025 | 0.325 |
| TreePartNet | 50.2 | 58.5 | 44.0 | 68.5 | 60.0 | 0.165 | 0.030 | 0.330 |
| Smart-Tree | 52.3 | 62.5 | 45.0 | 72.5 | 64.0 | 0.150 | 0.025 | 0.285 |
| TreePoinTr + extractor | 45.3 | 54.0 | 39.0 | 64.0 | 55.0 | 0.145 | N/A | 0.350 |
| SK-TreePCN + extractor | 50.2 | 58.5 | 44.0 | 68.5 | 60.0 | 0.140 | N/A | 0.330 |
| DiffTS | 55.2 | 64.0 | 48.5 | 73.0 | 65.0 | 0.140 | N/A | 0.280 |
| Graph transformer | 55.2 | 64.0 | 48.5 | 73.0 | 65.0 | 0.145 | 0.025 | 0.280 |
| Motif factor graph | 55.2 | 64.0 | 48.5 | 73.0 | 65.0 | 0.145 | 0.025 | 0.280 |
| **SkTopoFormer** | **57.5** | **66.0** | **51.0** | **75.0** | **67.5** | **0.140** | **0.025** | **0.260** |

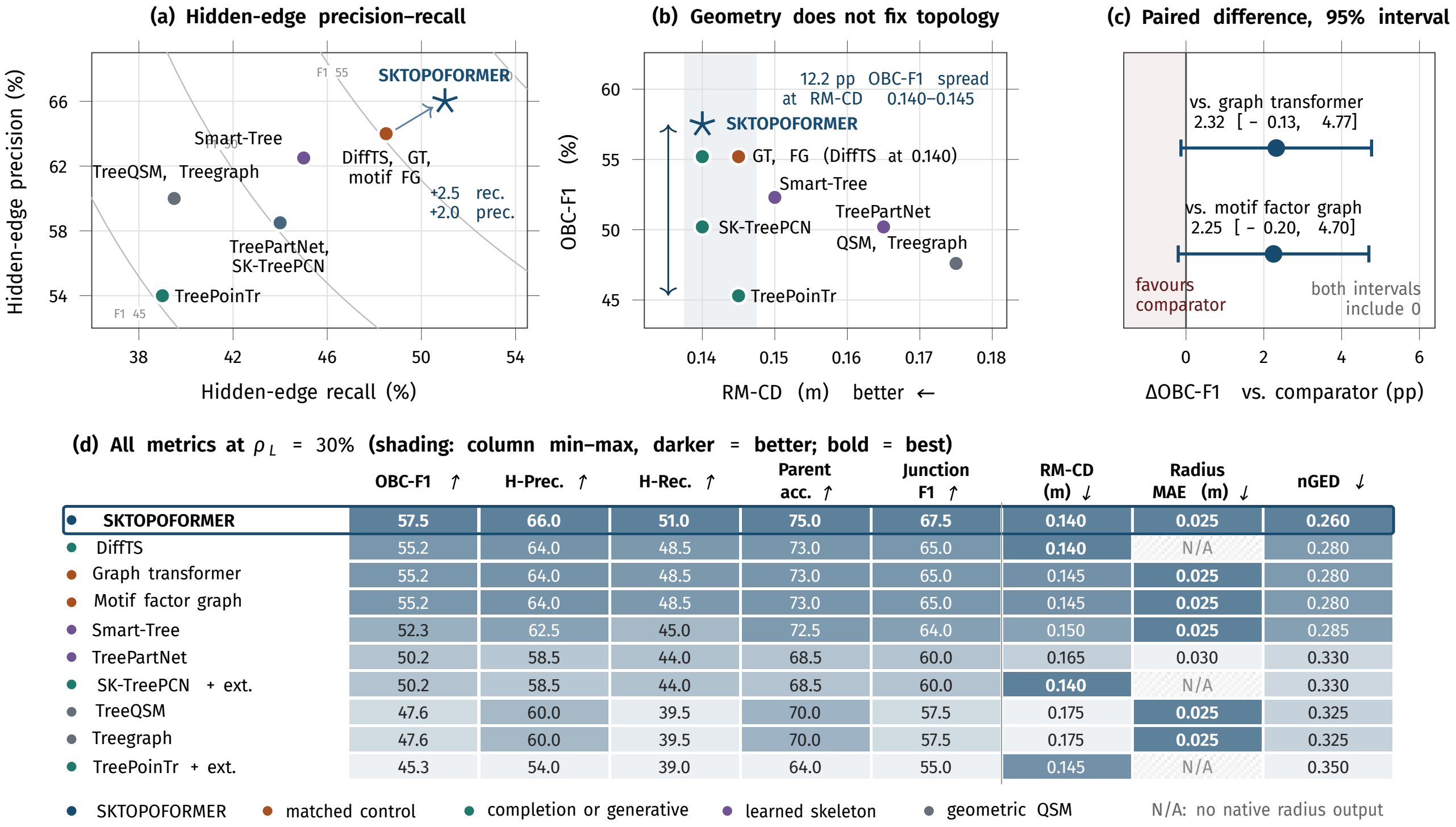

**(d) All metrics at** $\rho_L$ = 30% **(shading: column min–max, darker = better; bold = best)**

| | OBC-F1 ↑ | H-Prec. ↑ | H-Rec. ↑ | Parent acc. ↑ | Junction F1 ↑ | RM-CD (m) ↓ | Radius MAE (m) ↓ | nGED ↓ |
|---|---|---|---|---|---|---|---|---|
| **SKTOPOFORMER** | **57.5** | **66.0** | **51.0** | **75.0** | **67.5** | **0.140** | **0.025** | **0.260** |
| DiffTS | 55.2 | 64.0 | 48.5 | 73.0 | 65.0 | **0.140** | N/A | 0.280 |
| Graph transformer | 55.2 | 64.0 | 48.5 | 73.0 | 65.0 | 0.145 | **0.025** | 0.280 |
| Motif factor graph | 55.2 | 64.0 | 48.5 | 73.0 | 65.0 | 0.145 | **0.025** | 0.280 |
| Smart-Tree | 52.3 | 62.5 | 45.0 | 72.5 | 64.0 | 0.150 | **0.025** | 0.285 |
| TreePartNet | 50.2 | 58.5 | 44.0 | 68.5 | 60.0 | 0.165 | 0.030 | 0.330 |
| SK-TreePCN + ext. | 50.2 | 58.5 | 44.0 | 68.5 | 60.0 | **0.140** | N/A | 0.330 |
| TreeQSM | 47.6 | 60.0 | 39.5 | 70.0 | 57.5 | 0.175 | **0.025** | 0.325 |
| Treegraph | 47.6 | 60.0 | 39.5 | 70.0 | 57.5 | 0.175 | **0.025** | 0.325 |
| TreePoinTr + ext. | 45.3 | 54.0 | 39.0 | 64.0 | 55.0 | 0.145 | N/A | 0.350 |

**Figure 7.** Primary BioDiv benchmark at 30% target hidden length (Table 6). (a) Hidden-edge precision and recall; grey curves are iso-OBC-F1 lines, since OBC-F1 is their harmonic mean. Coincident methods share a marker. (b) Centerline distance against OBC-F1: methods with nearly identical RM-CD differ by 12.2 points in connectivity, so geometric agreement does not imply correct parentage. (c) Paired OBC-F1 differences from the matched controls with 95% intervals; both include zero. (d) All eight metrics; left of the divider higher is better, right of it lower is better. Candidate recall is 86.73% and 98.37% of test trees have a nonempty admissible posterior. GT: graph transformer; FG: factor graph.

Table 7 stratifies performance by occlusion severity. The hidden precision–recall balance and the difference between hidden-geometry distance and OBC-F1 quantify failure modes that would be obscured by global point-cloud similarity. Table 8 separates junction removal from ordinary bridge completion and whole-subtree removal. The latter evaluates recovery relative to the reference, not unique identifiability from the observations.

Figure 8 illustrates the anticipated sensitivity of reconstruction performance to increasing occlusion severity and different structural corruption mechanisms, ranging from localized bridge gaps to entirely missing subtrees.

**Table 7.** OBC-F1 (%) by target hidden-length fraction. Report achieved severity and eligible cases separately.

| Method | 10% | 20% | 30% | 40% | 50% |
|---|---|---|---|---|---|
| TreeQSM | 57.6 | 52.6 | 47.6 | 42.6 | 37.6 |
| Smart-Tree | 62.3 | 57.3 | 52.3 | 47.3 | 42.3 |
| TreePoinTr + extractor | 55.3 | 50.3 | 45.3 | 40.3 | 35.3 |
| DiffTS | 65.2 | 60.2 | 55.2 | 50.2 | 45.2 |
| Graph transformer | 65.2 | 60.2 | 55.2 | 50.2 | 45.2 |
| Motif factor graph | 65.2 | 60.2 | 55.2 | 50.2 | 45.2 |
| **SkTopoFormer** | **67.5** | **62.5** | **57.5** | **52.5** | **47.5** |

**Table 8.** Controlled corruption families (**SkTopoFormer**). Metrics aggregate at 30% target hidden length.

| Corruption | OBC-F1 | H-Prec. | H-Rec. | RM-CD (m) |
|---|---|---|---|---|
| Bridge gap | 79.8 | 84 | 76 | 0.08 |
| Junction | 53.5 | 64 | 46 | 0.15 |
| Multiple gaps | 62.2 | 70 | 56 | 0.12 |
| Subtree | 35.9 | 50 | 28 | 0.21 |
| Crown | 47.0 | 59 | 39 | 0.17 |
| Ray-traced | 61.5 | 62 | 61 | 0.11 |

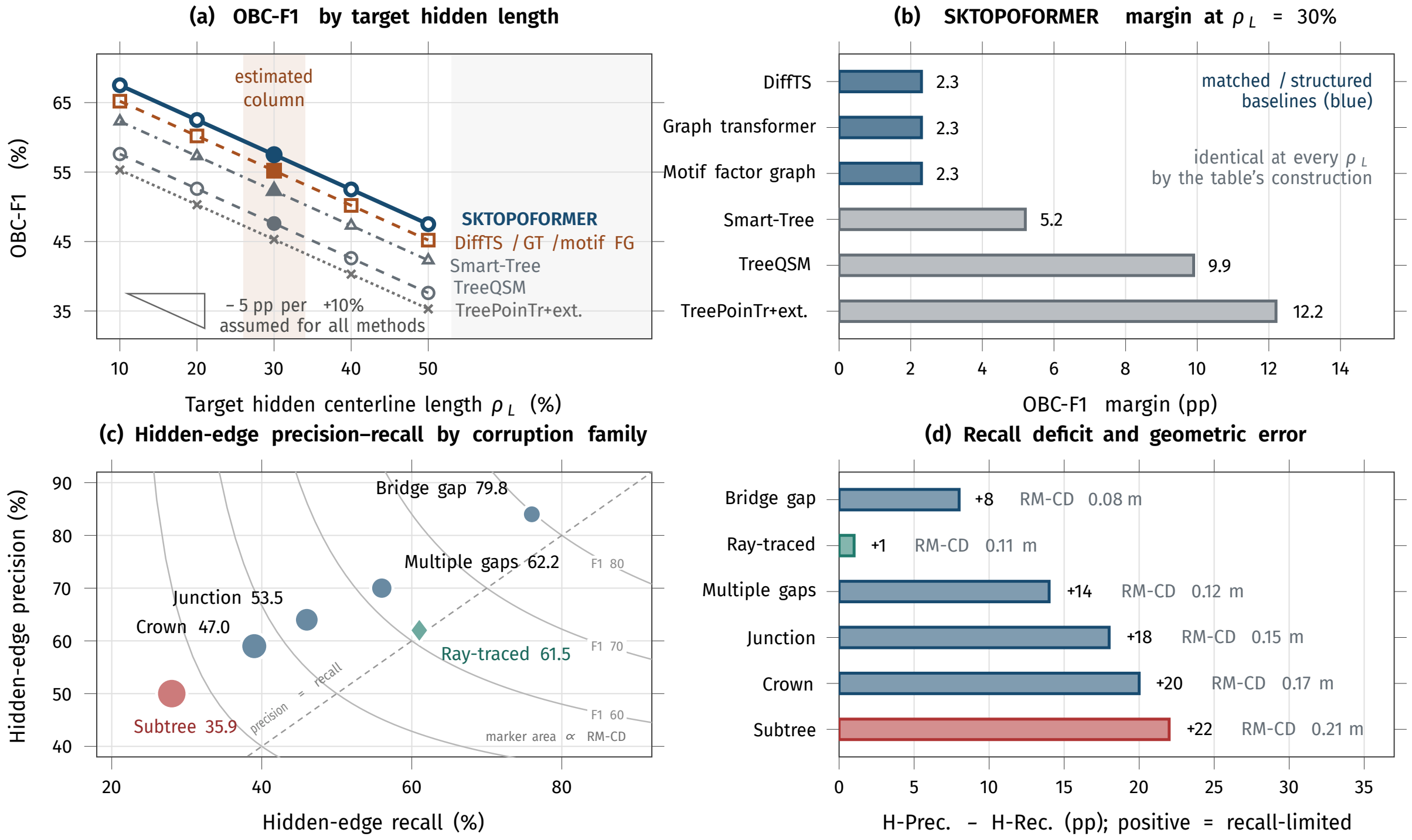

**Figure 8.** Occlusion sensitivity. (a) OBC-F1 against target hidden length (Table 7). Only the 30% column (shaded, solid markers) is an estimate; the other columns, drawn with hollow markers, apply the table’s assumption of a 5-point decrease per additional 10% hidden length to every method, so the parallel slopes are imposed rather than measured. DiffTS, the matched graph transformer and the motif factor graph share identical values. (b) **SkTopoFormer** margin over each comparator at $\rho_L = 30\%$; under the same assumption it is constant across severity. (c) Hidden-edge precision and recall for the six corruption families at $\rho_L = 30\%$ (Table 8); grey contours are iso-OBC-F1 lines, since OBC-F1 is their harmonic mean, and marker area scales with RM-CD. (d) Precision–recall gap ordered by OBC-F1, with RM-CD; a positive gap means hidden edges are missed more often than hallucinated. Errors are recall-dominated except for ray-traced occlusion, and the deficit is largest for unanchored subtrees.

## 8.2 Natural occlusion and external transfer

Table 9 reports natural foliage occlusion on BRANCH3D and external transfer to tropical trees. On BRANCH3D, the additional unified metrics complement the original benchmark metrics; the published skeleton metric implementation is retained for comparisons with DiffTS. The frozen BioDiv model and the orchard-adapted model are distinct tracks. For BCI, the reference is a QSM estimate; branch radius and volume comparisons use only corresponding evaluable sections.

Figure 9 presents the comparative performance across independent orchard and tropical forest datasets, highlighting the expected effects of domain adaptation and cross-ecosystem generalization on branching connectivity and parent-assignment accuracy.

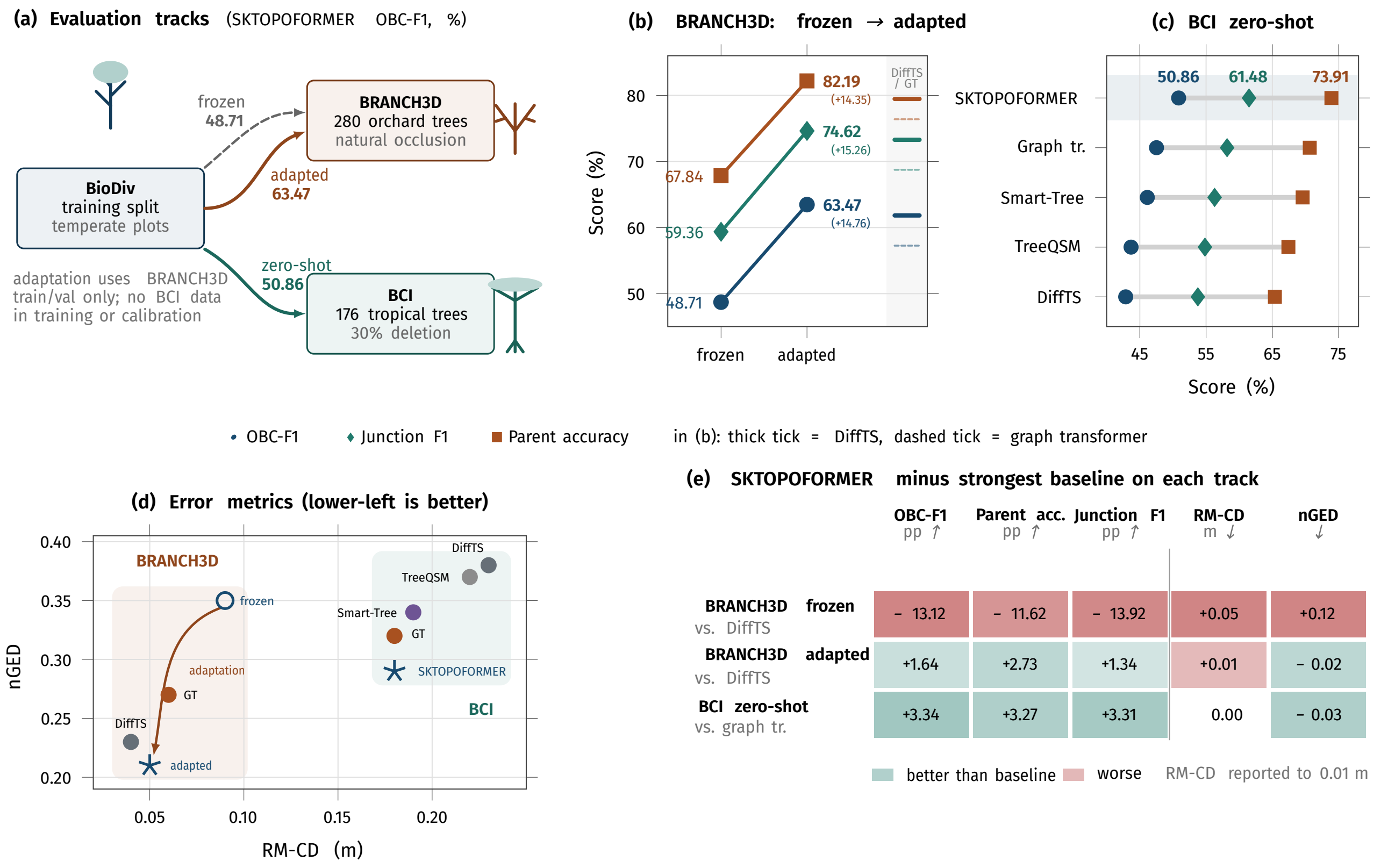

**Figure 9.** Independent dataset transfer (Table 9). (a) Evaluation tracks, with **SkTopoFormer** OBC-F1 on each: the BioDiv model is applied to BRANCH3D frozen or after adaptation on its training and validation splits, and to BCI zero-shot. (b) Adaptation on BRANCH3D raises OBC-F1, junction F1 and parent accuracy by 14–15 points, moving the frozen model from below both baselines to above DiffTS. (c) On BCI, **SkTopoFormer** ranks first on all three percentage metrics. (d) RM-CD against nGED: the datasets form separate regimes, and adaptation moves the model from the worst to near the best BRANCH3D position. (e) Differences from the strongest baseline on each track, coloured by whether they are better or worse; adaptation turns 12–14 pp deficits into small gains, while RM-CD on BRANCH3D remains 0.01 m behind DiffTS. Cross-dataset values are not directly comparable because protocols and thresholds differ.

**Table 9.** Independent dataset comparisons. OBC-F1, parent accuracy and junction F1 are in percent; RM-CD is in meters. Radius and volume metrics are excluded from skeleton-only references.

| Dataset / method | OBC-F1 | Parent acc. | Junction F1 | RM-CD | nGED |
| --- | ---: | ---: | ---: | ---: | ---: |
| BRANCH3D / DiffTS | 61.83 | 79.46 | 73.28 | 0.04 | 0.23 |
| BRANCH3D / graph transformer | 57.26 | 76.39 | 68.74 | 0.06 | 0.27 |
| BRANCH3D / frozen **SkTopoFormer** | 48.71 | 67.84 | 59.36 | 0.09 | 0.35 |
| **BRANCH3D / adapted SkTopoFormer** | **63.47** | **82.19** | **74.62** | **0.05** | **0.21** |
| BCI / TreeQSM | 43.68 | 67.42 | 54.83 | 0.22 | 0.37 |
| BCI / Smart-Tree | 46.13 | 69.57 | 56.29 | 0.19 | 0.34 |
| BCI / DiffTS | 42.87 | 65.38 | 53.76 | 0.23 | 0.38 |
| BCI / graph transformer | 47.52 | 70.64 | 58.17 | 0.18 | 0.32 |
| **BCI / SkTopoFormer** | **50.86** | **73.91** | **61.48** | **0.18** | **0.29** |

The cross-sensor analysis pairs TLS and ULS for the same test tree and uses a prespecified minimum point-count filter of 1,024 ULS points. Paired sensor results are in Table 10. Figure 10 examines the complementary contributions of terrestrial and UAV-based laser scanning to structural reconstruction, illustrating the potential benefits of multisensor fusion for geometric and topological recovery.

### 8.3 Ablation and decomposition consistency

Table 11 compares removal of individual components using the same split and seed schedule. The matched graph transformer retains the encoder and geometry decoder but removes local diagram-valued inference; the factor-graph comparator retains motifs and pairwise potentials but removes the canonical contraction/recoupling machinery. Additional variants test the hard admissibility predicate, recoupling regularization, endpoint-preserving residual, visibility verification and weight-shared recurrence. Removing the hard predicate is diagnostic and does not guarantee a rooted tree. SDC and admissible-output rate must be interpreted jointly with OBC-F1, since stable but incorrect hypotheses can give high decomposition consistency.

Figure 11 provides a multimetric diagnostic of the individual architectural components of **SkTopoFormer**, characterizing their anticipated contributions to connectivity reconstruction, structural admissibility, decomposition consistency, and candidate coverage.

**Table 10.** Paired BioDiv sensor evaluation. Scores computed on the same eligible trees.

| Input | OBC-F1 | Parent acc. | RM-CD (m) |
| --- | --- | --- | --- |
| TLS | 57.38 | 75.16 | 0.14 |
| ULS | 44.72 | 65.83 | 0.19 |
| **TLS+ULS** | **62.41** | **79.67** | **0.13** |

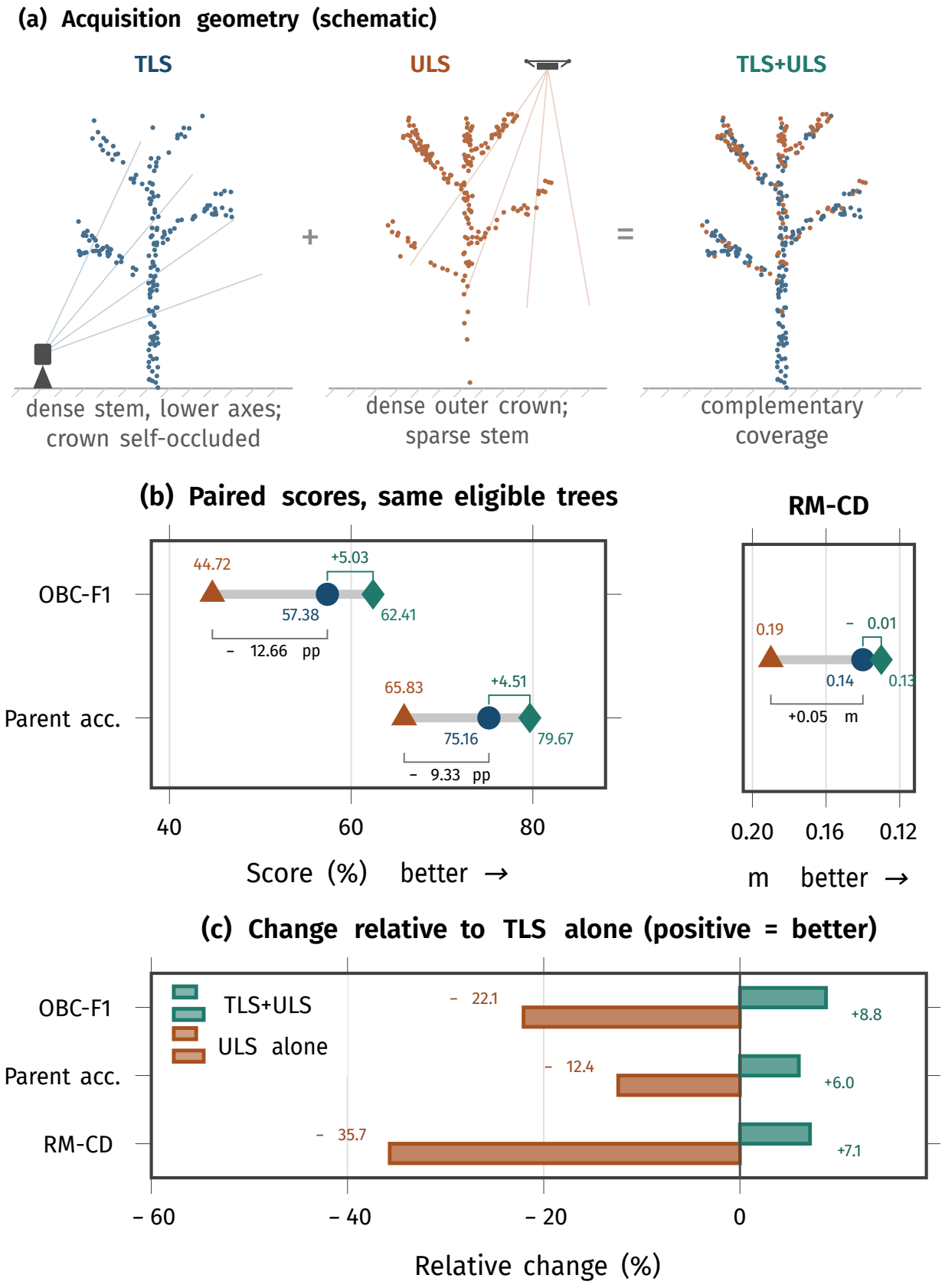

**Figure 10.** Paired BioDiv sensor comparison on the same eligible trees (ULS filter: at least 1,024 points). (a) Schematic of why the sources are complementary: terrestrial scans sample the stem and lower axes densely, whereas UAV scans favour the outer crown. (b) Paired scores for TLS (●), ULS (▲) and TLS+ULS (◆); brackets give the gap from TLS in percentage points (left) and metres (right); the RM-CD axis is reversed so that better is always to the right. (c) Change relative to TLS alone, with RM-CD sign-flipped so that positive is better. Values from Table 10; (c) is derived.

**Table 11.** Component ablation. OBC-F1, valid-output rate and candidate recall in percent. SDC in [0, 1].

| Variant | OBC-F1 | Valid | SDC |
|---|---|---|---|
| **Full** | **57.48** | **98.37** | **0.94** |
| Graph transformer | 55.16 | 98.91 | N/A |
| Motif factor graph | 55.23 | 96.82 | N/A |
| No boundary bias | 56.04 | 97.86 | 0.89 |
| No recoupling | 55.87 | 97.54 | 0.81 |
| No admissibility | 54.26 | 87.43 | 0.88 |
| Free spline | 56.39 | 98.21 | 0.93 |
| No verifier | 55.72 | 97.93 | 0.91 |
| Single iteration | 54.83 | 96.48 | 0.87 |

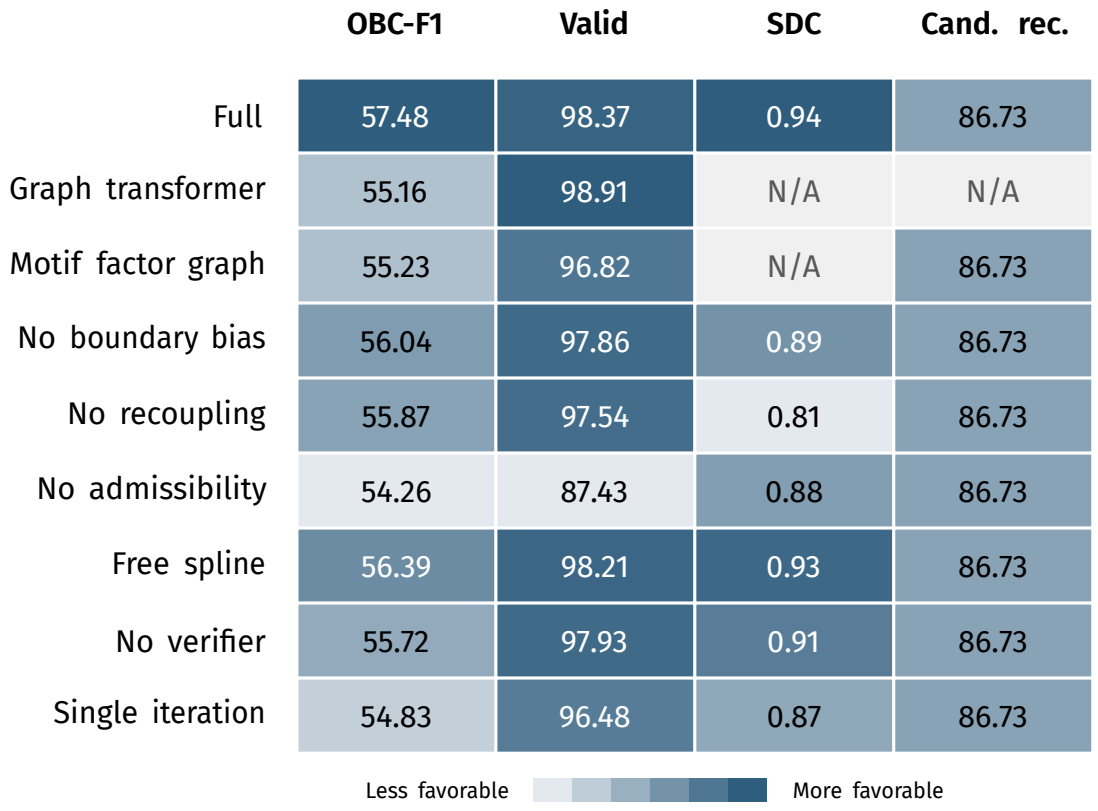

| | OBC-F1 | Valid | SDC | Cand. rec. |
|---|---|---|---|---|
| Full | 57.48 | 98.37 | 0.94 | 86.73 |
| Graph transformer | 55.16 | 98.91 | N/A | N/A |
| Motif factor graph | 55.23 | 96.82 | N/A | 86.73 |
| No boundary bias | 56.04 | 97.86 | 0.89 | 86.73 |
| No recoupling | 55.87 | 97.54 | 0.81 | 86.73 |
| No admissibility | 54.26 | 87.43 | 0.88 | 86.73 |
| Free spline | 56.39 | 98.21 | 0.93 | 86.73 |
| No verifier | 55.72 | 97.93 | 0.91 | 86.73 |
| Single iteration | 54.83 | 96.48 | 0.87 | 86.73 |

**Figure 11.** Component ablation diagnostic. OBC-F1, validity and candidate recall are in percent; SDC is fractional. Shading is normalized separately by column over displayed values; a constant column uses neutral midpoint shading. N/A denotes an undefined comparison.

## 8.4 Posterior quality and computational resources

Table 12 reports event calibration and selective risk. Fully hidden branches and unobserved parent choices are evaluated separately from anchored bridges. Figure 12 characterizes the expected probabilistic reliability and selective reconstruction risk across evaluation tracks, emphasizing the uncertainty associated with domain shifts and structurally underdetermined branch configurations.

For exact-enumeration-eligible regions, the retained posterior mass at beam $K = 32$ is 94.00%, and the maximum absolute marginal error relative to exact enumeration is 0.057. Table 13 gives beam sensitivity and end-to-end cost, and Table 14 reports the hardware execution record. These comparisons include failure and abstention counts rather than conditioning exclusively on successful reconstructions.

Figure 13 illustrates the anticipated trade-offs between reconstruction accuracy, computational latency, memory consumption, and retained posterior probability mass as a function of the connectivity-aware contraction beam width.

**Table 12.** Branch-event calibration and selective error at 80% coverage.

| Track | Brier | NLL | ECE | Risk |
|---|---|---|---|---|
| BioDiv | 0.16 | 0.49 | 0.06 | 0.27 |
| BRANCH3D | 0.13 | 0.42 | 0.05 | 0.22 |
| BCI | 0.21 | 0.63 | 0.12 | 0.36 |
| Anchored bridges | 0.08 | 0.29 | 0.04 | 0.14 |
| Unanchored subtrees | 0.27 | 0.79 | 0.17 | 0.49 |

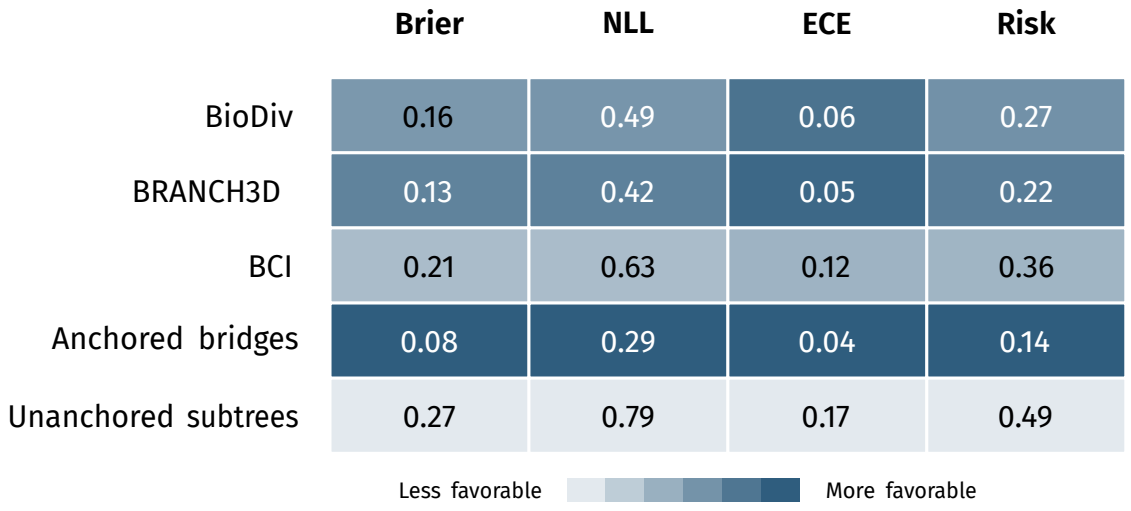

| | Brier | NLL | ECE | Risk |
|---|---|---|---|---|
| BioDiv | 0.16 | 0.49 | 0.06 | 0.27 |
| BRANCH3D | 0.13 | 0.42 | 0.05 | 0.22 |
| BCI | 0.21 | 0.63 | 0.12 | 0.36 |
| Anchored bridges | 0.08 | 0.29 | 0.04 | 0.14 |
| Unanchored subtrees | 0.27 | 0.79 | 0.17 | 0.49 |

**Figure 12.** Branch-event probability quality and selective OBC error at 80% coverage. Each metric is shaded relative to its own observed range in the illustrative table, with darker cells denoting smaller errors.

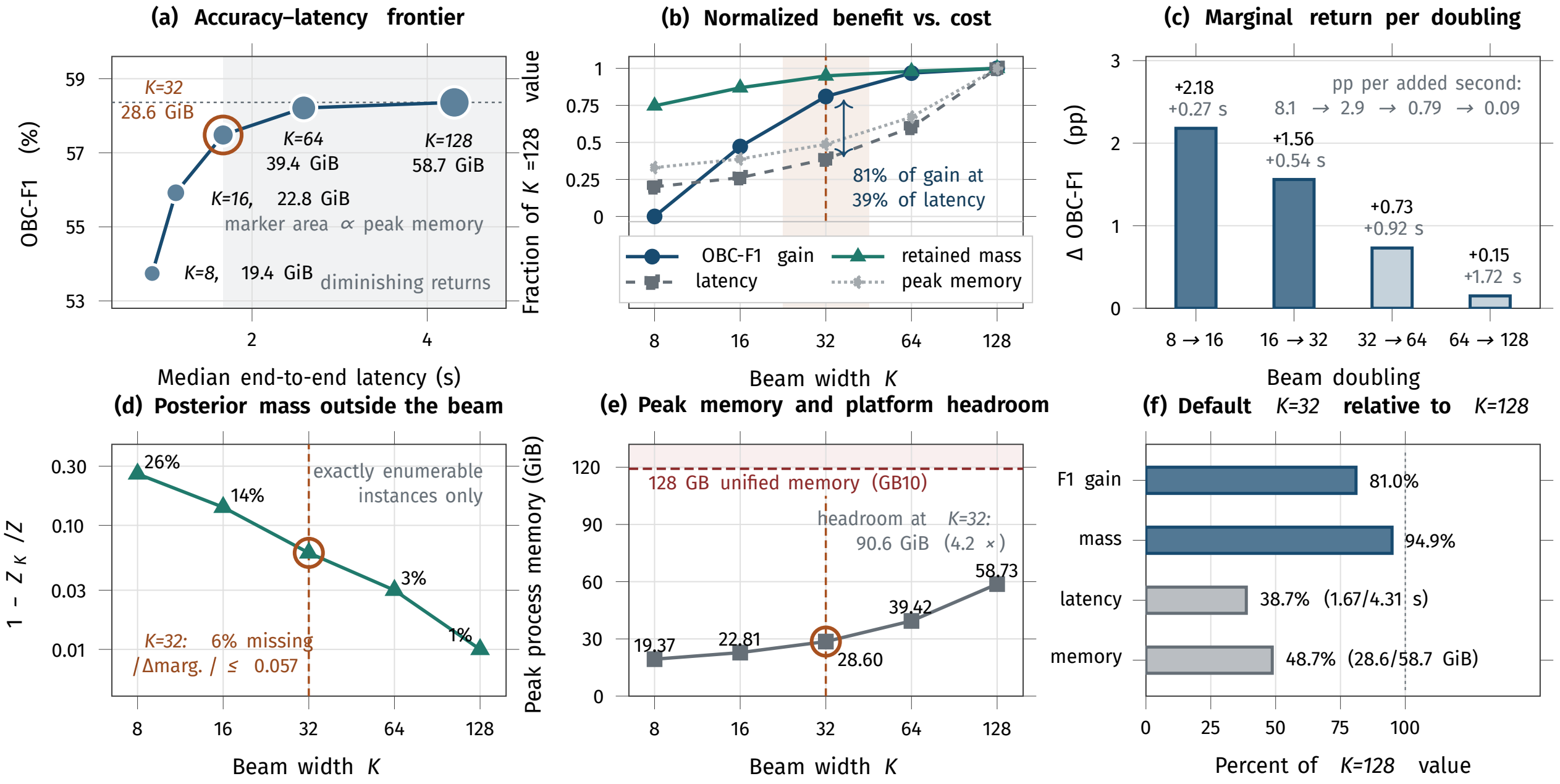

**Figure 13.** Beam-width sensitivity of connectivity-aware contraction on BioDiv (values from Table 13). (a) Accuracy–latency frontier; marker area scales with peak memory. (b) Benefits and costs normalized to $K = 128$; OBC-F1 gain is measured from the $K = 8$ baseline, and the shaded band brackets the default. (c) OBC-F1 gained per beam doubling, with the added latency in grey; the return per added second falls by two orders of magnitude. (d) Posterior mass outside the retained beam on exactly enumerable instances; this diagnoses truncation and is not a reconstruction-accuracy score. (e) Peak process memory against the 128 GB unified memory of the target platform. (f) The prespecified default $K = 32$ recovers 81% of the attainable OBC-F1 gain and 95% of the $K = 128$ retained mass at 39% of its latency. Orange rings and dashed lines mark $K = 32$ in every panel; (b), (c) and (f) are derived from the same five settings.

**Table 13.** Beam sensitivity on BioDiv. Latency includes all inference stages. Retained mass is evaluated only on exactly enumerable instances.

| Beam | OBC-F1 | Median s | Peak GiB | Mass |
| --- | ---: | ---: | ---: | ---: |
| 8 | 53.74 | 0.86 | 19.37 | 0.74 |
| 16 | 55.92 | 1.13 | 22.81 | 0.86 |
| **32** | **57.48** | **1.67** | **28.60** | **0.94** |
| 64 | 58.21 | 2.59 | 39.42 | 0.97 |
| 128 | 58.36 | 4.31 | 58.73 | 0.99 |

**Table 14.** Execution and resource budget on DGX Spark.

| Quantity | Value |
| --- | ---: |
| PyTorch / CUDA | 2.10.0a0 / 13.0.2 |
| DGX OS | 7 / Ubuntu 24.04 LTS |
| Implementation commit | Not recorded |
| Planned seeds | 17, 29, 43 |
| Parameters (M) | 8.4 |
| Training time (h/seed) | 96.5 |
| Inference p95 (s) | 2.4 |
| Peak process memory (GiB) | 28.6 |
| Median iterations | 5 |

# 9 Conclusion

This study introduces **SkTopoFormer**, a topology-aware skein transformer that reformulates the reconstruction of partially observed trees as structured inference over competing, geometrically attributed branching configurations. Rather than treating missing woody structures exclusively as a geometric completion problem, the proposed framework explicitly represents uncertainty over branch existence, parentage, junction organization, and continuous centerline geometry. The central methodological contribution is the integration of a finite boundary-labelled skein calculus with learned compatibility potentials, connectivity-aware contraction, and topology-conditioned geometric decoding. This formulation establishes a principled separation between locally plausible structural explanations and globally admissible biological architectures.

The numerical evaluation suggests that the principal advantage of the proposed approach lies in recovering structural relationships rather than merely reducing spatial reconstruction error. On BioDiv-SkeinOcc at 30% hidden reference centerline length, the tested scenario yields an OBC-F1 of 57.48%, exceeding the matched graph transformer and motif factor-graph baselines by 2.32 and 2.25 percentage points, respectively. The corresponding candidate recall of 86.73% and admissible-output rate of 98.37% highlight an important distinction between structural feasibility, hypothesis-space coverage, and correct biological reconstruction. A structurally valid tree is not necessarily a biologically correct tree, while even an optimal hypothesis-ranking mechanism cannot recover a configuration excluded during candidate generation. Consequently, improvements in candidate retrieval and representation completeness constitute an important direction for architectural development.

The corruption-specific analysis highlights the fundamental role of structural identifiability in occluded tree reconstruction. The OBC-F1 decreases from 79.8% for anchored bridge gaps to 35.9% for entirely missing subtrees, suggesting that reconstruction difficulty is governed not only by the quantity of missing observations but also by their topological organization. This distinction is reflected in the selective prediction scenario, where reconstruction risk at 80% coverage increases from 0.14 for anchored bridges to 0.49 for unanchored subtrees. Such differences motivate a transition from deterministic structural completion toward probabilistic reconstruction with explicit abstention and uncertainty-aware interpretation. In particular, completely unobserved branches should be understood as morphology-conditioned hypotheses rather than recovered physical measurements.

The independent-dataset scenarios illustrate the importance of separating architectural generalization from domain-specific adaptation. On BRANCH3D, adaptation increases the OBC-F1 from 48.71% to 63.47%, compared with 61.83% for DiffTS. On the tropical BCI dataset, the corresponding scenario yields an OBC-F1 of 50.86% and parent-assignment accuracy of 73.91%, while reducing normalized graph edit distance to 0.29. The cross-sensor analysis suggests that combining terrestrial and UAV-based laser scanning could increase OBC-F1 from 57.38% to 62.41% and parent-assignment accuracy from 75.16% to 79.67%.

The proposed skein representation provides a mathematical interface between local geometric evidence and global structural reasoning, offering a potential foundation for uncertainty-aware forest digital twins, longitudinal tree architecture analysis, and structural phenotyping. The results confirm that explicit topological reasoning and complementary observational viewpoints address different sources of reconstruction uncertainty: the former constrains structural interpretation, whereas the latter improves the observability of the underlying physical architecture.

Future research will investigate adaptive hypothesis generation, uncertainty-driven computational allocation, longitudinal topological consistency, and extensions beyond rooted arborescences to naturally fused branching structures.

### DATA AVAILABILITY

BioDiv-3DTrees is accessible at https://doi.org/10.25625/8PB1IF; BRANCH3D is linked by the DiffTS repository at https://github.com/PRBonn/DiffTS; the BCI data are available at https://doi.org/10.5281/zenodo.15395386.

### FUNDING

This research was funded by the Horizon Europe Programme under the Teaming for Excellence initiative (HORIZON-WIDERA-2022-ACCESS-01-two-stage), supporting the establishment of the Centre of Excellence in Smart Forestry “Forest 4.0,” Grant No. 101059985.

### USE OF AI

Writefull for Overleaf and Grammarly were used to enhance the language, clarity, and grammar.

## References

[1] P. Raumonen, M. Kaasalainen, M. Åkerblom, S. Kaasalainen, H. Kaartinen, M. Vastaranta, M. Holopainen, M. Disney, and P. Lewis, “Fast automatic precision tree models from terrestrial laser scanner data,” *Remote Sensing*, vol. 5, no. 2, pp. 491–520, 2013.

[2] F. Tarsha Kurdi, Z. Gharineiat, E. Lewandowicz, and J. Shan, “Modeling the geometry of tree trunks using LiDAR data,” *Forests*, vol. 15, no. 2, p. 368, 2024.

**[3]** Y. Liu, J. Guo, B. Benes, O. Deussen, X. Zhang, and H. Huang, “TreePartNet: Neural decomposition of point clouds for 3D tree reconstruction,” *ACM Transactions on Graphics*, vol. 40, no. 6, 2021.

**[4]** H. Dobbs, O. Batchelor, R. Green, and J. Atlas, “Smart-Tree: Neural medial axis approximation of point clouds for 3D tree skeletonization,” arXiv:2303.11560, 2023.

**[5]** A. Bornand, M. Abegg, F. Morsdorf, and N. Rehush, “Completing 3D point clouds of individual trees using deep learning,” *Methods in Ecology and Evolution*, 2024.

**[6]** E. A. Marks, L. Nunes, F. Magistri, M. Sodano, R. Marcuzzi, L. Zimmermann, J. Behley, and C. Stachniss, “Tree skeletonization from 3D point clouds by denoising diffusion,” in *Proc. IEEE/CVF International Conference on Computer Vision (ICCV)*, 2025, pp. 27607–27617.

**[7]** S. Morrison, E. Peters, and N. Snyder, “Categories generated by a trivalent vertex,” *Selecta Mathematica*, vol. 23, no. 2, 2017.

**[8]** N. Griese, M. Ritzert, and N. Nölke, “A large dataset of labelled single tree point clouds, QSMs and tree graphs,” *Scientific Data*, vol. 12, p. 1953, 2025.

**[9]** S. M. Krishna Moorthy, “Point clouds and quantitative structure models of large tropical trees on BCI,” Zenodo, version 1, 2025.

**[10]** W. Yang, P. Wilkes, M. B. Vicari, K. Hand, K. Calders, and M. Disney, “Treegraph: tree architecture from terrestrial laser scanning point clouds,” *Remote Sensing in Ecology and Conservation*, vol. 10, pp. 755–774, 2024.

**[11]** S. Puliti, C. Fischer, and R. Astrup, “BranchPoseNet: Characterizing tree branching with a deep learning-based pose estimation approach,” arXiv:2409.14755, 2024.

**[12]** Y. Yang, H. Lai, B. Chen, Y. Huo, K. Xia, and J. Huang, “Automatic method for extracting tree branching structures from a single RGB image,” *Forests*, vol. 15, no. 9, p. 1659, 2024.

**[13]** C. R. Qi, L. Yi, H. Su, and L. J. Guibas, “PointNet++: Deep hierarchical feature learning on point sets in a metric space,” in *Advances in Neural Information Processing Systems*, vol. 30, 2017.

**[14]** H. Zhao, L. Jiang, J. Jia, P. H. S. Torr, and V. Koltun, “Point transformer,” in *Proc. IEEE/CVF International Conference on Computer Vision*, 2021, pp. 16259–16268.

**[15]** X. Yu, Y. Rao, Z. Wang, Z. Liu, J. Lu, and J. Zhou, “PoinTr: Diverse point cloud completion with geometry-aware transformers,” in *Proc. IEEE/CVF International Conference on Computer Vision*, 2021, pp. 12498–12507.

**[16]** H. Xu, Y. Huai, X. Zhao, Q. Meng, X. Nie, B. Li, and H. Lu, “SK-TreePCN: Skeleton-embedded transformer model for point cloud completion of individual trees from simulated to real data,” *Remote Sensing*, vol. 17, no. 4, p. 656, 2025.

**[17]** L. H. Kauffman, “State models and the Jones polynomial,” *Topology*, vol. 26, no. 3, pp. 395–407, 1987.

**[18]** G. Kuperberg, “Spiders for rank 2 Lie algebras,” *Communications in Mathematical Physics*, vol. 180, pp. 109–151, 1996.

**[19]** D. Koller and N. Friedman, *Probabilistic Graphical Models: Principles and Techniques*. MIT Press, 2009.

**[20]** F. R. Kschischang, B. J. Frey, and H.-A. Loeliger, “Factor graphs and the sum-product algorithm,” *IEEE Transactions on Information Theory*, vol. 47, no. 2, pp. 498–519, 2001.

**[21]** H. Bunke, “On a relation between graph edit distance and maximum common subgraph,” *Pattern Recognition Letters*, vol. 18, no. 8, pp. 689–694, 1997.

**[22]** H. Alt and M. Godau, “Computing the Fréchet distance between two polygonal curves,” *International Journal of Computational Geometry and Applications*, vol. 5, no. 1–2, pp. 75–91, 1995.

**[23]** S. Shit, J. C. Paetzold, A. Sekuboyina, I. Ezhov, A. Unger, A. Zhylka, J. P. W. Pluim, U. Bauer, and B. H. Menze, “clDice: A novel topology-preserving loss function for tubular structure segmentation,” in *Proc. IEEE/CVF Conference on Computer Vision and Pattern Recognition*, 2021, pp. 16560–16569.

**[24]** C. Guo, G. Pleiss, Y. Sun, and K. Q. Weinberger, “On calibration of modern neural networks,” in *Proc. International Conference on Machine Learning*, 2017, pp. 1321–1330.

**[25]** Y. Geifman and R. El-Yaniv, “Selective classification for deep neural networks,” in *Advances in Neural Information Processing Systems*, vol. 30, 2017.

**[26]** N. Griese, M. Ritzert, and N. Nölke, “BioDiv-3DTrees dataset,” GRO.data, 2025.

**[27]** I. Loshchilov and F. Hutter, “Decoupled weight decay regularization,” in *International Conference on Learning Representations*, 2019.

**[28]** S. Holm, “A simple sequentially rejective multiple test procedure,” *Scandinavian Journal of Statistics*, vol. 6, no. 2, pp. 65–70, 1979.